\documentclass[10pt,twocolumn,letterpaper]{article}

\usepackage[pagenumbers]{cvpr}
\usepackage{cuted}
\usepackage{currfile}
\usepackage{caption}

\usepackage{amsmath,amsfonts,bm}

\def\eqref#1{equation~\ref{#1}}

\def\1{\bm{1}}

\def\vb{{\bm{b}}}

\def\vd{{\bm{d}}}

\def\vh{{\bm{h}}}

\def\vw{{\bm{w}}}

\def\vz{{\bm{z}}}

\def\mA{{\bm{A}}}

\def\mL{{\bm{L}}}

\def\mW{{\bm{W}}}

\DeclareMathAlphabet{\mathsfit}{\encodingdefault}{\sfdefault}{m}{sl}
\SetMathAlphabet{\mathsfit}{bold}{\encodingdefault}{\sfdefault}{bx}{n}

\newcommand{\R}{\mathbb{R}}

\usepackage{algorithm}
\usepackage{algorithmic}
\usepackage{pifont}
\graphicspath{{figures/img/}}

\newcommand{\placeholder}[1]{#1}

\usepackage{colortbl}

\definecolor{cvprblue}{rgb}{0.21,0.49,0.74}
\usepackage[pagebackref,breaklinks,colorlinks,allcolors=cvprblue]{hyperref}

\makeatletter
\ExplSyntaxOn
\tl_set:NV \l_tmpa_tl \output
\regex_replace_once:nnNTF
  { \c{if@lastviper} \c{else} \c{@emptycol} \c{fi}
    \c{if@twocolumn} \c{if@firstcolumn} \c{else} \c{@emptycol} \c{fi} \c{fi} }
  { \c{if@lastviper} \c{if@twocolumn} \c{if@firstcolumn} \c{else} \c{@emptycol} \c{fi} \c{fi}
    \c{else} \c{@emptycol} \c{fi} }
  \l_tmpa_tl
  { \output = \exp_after:wN { \l_tmpa_tl } }
  { \PackageWarningNoLine { supp } { cuted~output~patch~not~applied~(cuted.sty~changed?) } }
\ExplSyntaxOff
\makeatother

\def\paperID{0} \def\confName{CVPR}
\def\confYear{2027}

\title{\texorpdfstring{\raisebox{-0.18em}{\includegraphics[height=1.35em]{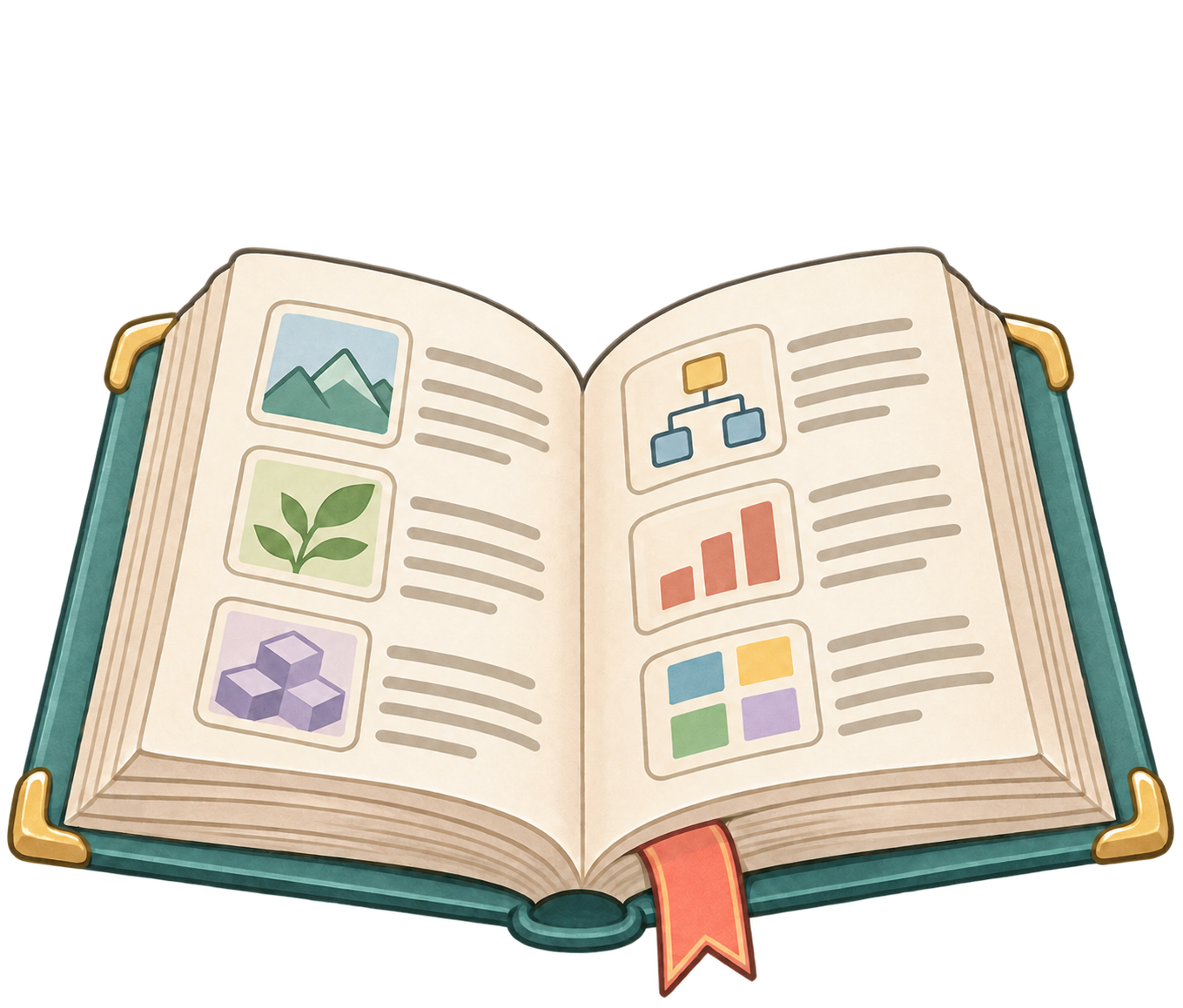}}\hspace{0.25em}}{}CityPedia: Mask-Grounded Concept Acquisition for Urban Visual Analysis}

\author{Ruixuan Zhang\quad
Juexiao Zhang\quad
Zerun Liu\quad
Kaan Ozbay\textsuperscript{\ding{41}}\quad
Chen Feng\textsuperscript{\ding{41}}\\[3pt]
New York University
}

\newcommand{\projectpageurl}{https://ai4ce.github.io/CityPedia/}
\makeatletter
\apptocmd{\@maketitle}{\vspace{-16pt}{\centering\large
    \ifx\projectpageurl\@empty
      \textbf{\texttt{[add URL here]}}\else
      \expandafter\url\expandafter{\projectpageurl}\fi\par}\vspace{-7pt}}{}{\PackageError{citypedia}{Could not add the project-page line}{Check the title template.}}
\makeatother

\extrafloats{100}
\newif\ifCityPediaMainBody
\CityPediaMainBodytrue
\AddToHook{cmd/@makecol/before}[citypedia-main-bottom]{\ifCityPediaMainBody
    \ifnum\value{page}=\getpagerefnumber{layout:main-text-end}\relax
      \raggedbottom
    \else
      \flushbottom
    \fi
  \fi
}
\begin{document}
\maketitle
\begingroup
\renewcommand{\thefootnote}{\ding{41}}
\footnotetext[0]{Corresponding authors: \texttt{\{kaan.ozbay, cfeng\}@nyu.edu}.}
\endgroup
\begin{strip}
\centering
  \includegraphics[width=\linewidth]{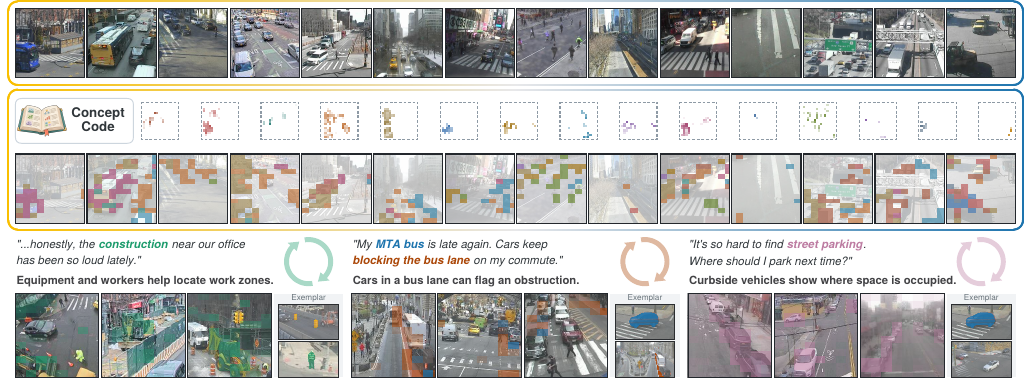}
  \captionsetup{hypcap=false}
\captionof{figure}{\textbf{Concepts read from learned codes.} CityPedia encodes a city camera archive once into sparse patch codes, and a few masks fit a sparse head that grounds and retrieves a concept. The top panel shows archive frames, reusable atoms and the raw activations of these atoms on the frames. The bottom panels show work-zone, bus-lane and curbside queries, each guided by the masked exemplars on its right.}
  \captionsetup{hypcap=true}
  \label{fig:teaser}
  \vspace{6pt}
\end{strip}

\begin{abstract}
Urban cameras (traffic surveillance or in-vehicle dashcams) generate vast amounts of footage, creating a need for reusable representations that support retrieval and localization of new concepts without repeatedly processing the archive. Current methods either run over the archive again for each new question, or use image-level embeddings for retrieval only. CityPedia encodes each frame once into a sparse, spatially resolved visual encyclopedia that supports later queries without rerunning the image encoder. A sparse autoencoder decomposes patch tokens from a frozen vision-language model (VLM) into recurring visual atoms learned without labels. Visual examples connect these atoms to the concepts analysts wish to name and study. Given a few masked exemplars, a sparse head learns a weighted combination of atoms for each concept, while an atom co-occurrence graph improves exemplar efficiency. On three public urban datasets, CityPedia supports concept grounding and outperforms zero-shot retrieval using the same VLM's pooled embeddings on single-class and composite queries. On large-scale real-world footage from New York City traffic cameras, CityPedia enables urban analyses corroborated by third-party records and expert assessment, demonstrating the utility of its reusable representation for exploring city-scale visual archives.

\end{abstract}
\vspace{-18pt}

\section{Introduction}\label{sec:intro}

Analyzing the visual record of a city is a long-standing problem in computer vision~\citep{doersch2015makes}, with applications in urban planning and transportation~\citep{naik2017computer, biljecki2021street, zhang2025language}. Public cameras continuously capture city life, accumulating vast archives of footage. An analyst can draw on many concepts to understand a city but may recognize a concept of interest only after seeing a case, such as a car in a bus lane, and then seeks similar cases and where the concept appears in each frame. Such analysis calls for a reusable representation that supports retrieval and localization of concepts that become relevant only after the archive has been encoded.

\begingroup
\clubpenalty=10000
\makeatletter\@clubpenalty=10000\makeatother
Recent models solve parts of this task. Vision-language models (VLMs) such as CLIP~\citep{radford2021learning}, SigLIP~\citep{zhai2023sigmoid} and Qwen3-VL-Embedding~\citep{li2026qwen3} rank stored image embeddings by their similarity with a text query, open-vocabulary detection~\citep{liu2024grounding} and segmentation models~\citep{carion2026sam} locate a named concept, and multimodal large language models (MLLMs) reason about what images show. However, on a city-scale archive these tools fall short: a pooled VLM embedding scores a whole frame, so it hides where the frame matches and is coarse for noisy real-world frames where a concept covers only a few patches. Open-vocabulary models and MLLMs find fine-grained visual evidence but must be run again for each new kind of prompt. None keeps a reusable form that locates a new concept without rerunning the image encoder.
\par
\endgroup

We hypothesize that urban images share recurring visual patterns, such as colors, shapes, and textures, that can serve as reusable building blocks. A shared dictionary of these patterns could represent a growing image archive through different combinations of the same units, supporting subsequent analyses without repeatedly encoding the images. This motivates our use of sparse autoencoders (SAEs), which learn a dictionary of directions, termed \emph{atoms}, and represent each input feature through sparse activations over this dictionary. Sparsity encourages each representation to use only a small subset of atoms, yielding compact and selective descriptions. Prior work has found interpretable SAE atoms in language models~\citep{bricken2023towards, huben2024sparse} and vision models~\citep{joseph2025steering, pach2026sparse}. To support grounding as well as retrieval, these descriptions must also retain spatial information. Learning the dictionary over patch tokens from a frozen VLM preserves the correspondence between each sparse code and its image region. The remaining challenge is to connect these reusable visual atoms to the target concepts to be analyzed.

\begin{figure}[t]
  \centering
  \includegraphics[width=\linewidth]{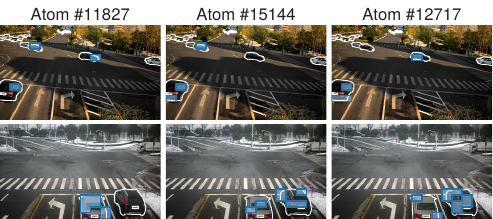}
  \caption{\textbf{One concept, several atoms.} Blue: active patches of three atoms of the car head ($k=4$, data source: TSP6K~\cite{jiang2024traffic}). White: annotated cars. Each atom covers only some cars or car parts.}
  \label{fig:failure-case}
\end{figure}

The works most relevant to ours are DN-CBM~\citep{rao2024discover} and PatchSAE~\citep{lim2025sparse}. DN-CBM assigns names from a fixed vocabulary set to SAE atoms learned from CLIP's pooled output embedding. These atoms lack spatial information, and a fixed vocabulary limits how analysts can specify the concepts they wish to study. PatchSAE instead learns atoms from patch tokens, preserving spatial information, but operates on individual atoms. In our example, each atom that contributes most to finding cars covers only a subset of cars or car parts (Figures~\ref{fig:failure-case} and~\ref{fig:public-atoms}). No single atom consistently captures the full concept. These observations motivate a concept-level readout that combines evidence across atoms.

We propose CityPedia (Figure~\ref{fig:teaser}), which combines a reusable sparse patch representation with a concept-level readout. CityPedia learns an SAE on patch tokens from a frozen VLM and encodes each frame once into reusable sparse patch codes. Visual examples connect these learned atoms to concepts that analysts wish to name and study. Given a few \emph{masked exemplars}, images in which the target concept is marked, CityPedia fits a \emph{sparse head} on the corresponding patch codes, using the masks as patch-level supervision. The head learns a weighted combination of atoms to retrieve the concept and ground it patch by patch. However, a few exemplars may cover only some of the visual patterns associated with a concept. To address this limited evidence, a \emph{graph adaptor} regularizes the head using the atom co-occurrence graph built from the training corpus. This allows atoms connected in the graph to receive weight even when they are not activated by the exemplars.

We evaluate both the retrieval and grounding capabilities of CityPedia and the utility of its reusable representation for city-scale analysis. On three public urban datasets spanning traffic surveillance and in-vehicle imagery, CityPedia supports concept grounding and outperforms zero-shot retrieval from the same VLM's pooled output embedding on single-class and composite queries, from a few masked exemplars and across four VLMs (Tables~\ref{tab:public-main} and~\ref{tab:backbone-budget}). On a large-scale New York City traffic camera archive, queries over the stored codes yield spatiotemporal rankings consistent with independent records of bus routes and school days (Figure~\ref{fig:nyc-boroughs}). Additional spatial queries defined after encoding demonstrate how the same representation supports new analyses without reprocessing the archive (Section~\ref{sec:discoveries}).

In summary, our contributions are as follows:
\begin{itemize}
\item We introduce CityPedia, a reusable representation for urban visual analysis that encodes millions of frames once into sparse patch codes and supports subsequent concept retrieval and grounding.
\item We address the distribution of a concept across multiple SAE atoms with a sparse concept head, and introduce a graph adaptor that uses atom co-occurrence to supplement the limited coverage of a few masked exemplars.
\item We evaluate CityPedia on three public urban datasets and four VLMs, and demonstrate its utility for real-world urban analysis through verified spatiotemporal findings on a large-scale New York City camera archive.
\end{itemize}

\section{Related Work}
\label{sec:related_work}

\paragraph{Urban visual analysis.}
Urban imagery supports studies of cities through their visual appearance~\citep{biljecki2021street}. Existing work identifies city-defining elements and styles~\citep{doersch2015makes, jae2013style}, predicts urban attributes from image collections~\citep{arietta2014city, gebru2017using}, and measures urban change and perception~\citep{naik2017computer, dubey2016deep}. GeoStyle~\citep{mall2019geostyle} further examines how visual styles vary across place and time. To support repeated queries, video analysis systems index footage by storing detected object classes~\citep{hsieh2018focus}, embeddings trained to approximate a target labeler~\citep{kang2022tasti}, or key-frame embeddings with bounding boxes~\citep{liu2025lovo}. Foundation-model systems describe differences between image sets~\citep{dunlap2024describing}, cluster images using a text criterion~\citep{kwon2024image}, or propose criteria for organizing a collection~\citep{liu2026organizing}. At city scale, Visual Chronicles~\citep{deng2025visual} uses an MLLM to describe local changes in Street View imagery and analyze trends, although a new kind of question requires another MLLM pass. SAM~3~\citep{carion2026sam} provides instance masks from text or visual exemplars. Stored categories and descriptions can constrain later concept definitions, while concept-prompted segmentation requires another inference pass for a new concept. CityPedia stores reusable sparse patch codes from which visually specified concepts can be acquired, retrieved, and localized after encoding.

\paragraph{Concept-based interpretability.}
Concept-based methods explain model behavior through human-readable semantic units. Concept bottleneck models~\citep{koh2020concept} use labeled concepts as an intermediate representation, while Label-free CBM~\citep{oikarinen2023label} removes the need for concept annotations. SpLiCE~\citep{bhalla2024interpreting} decomposes a CLIP embedding into a sparse linear combination of interpretable concepts. Other methods explain individual units: Network Dissection~\citep{bau2017network} associates units with concepts through segmentation overlap, MILAN~\citep{hernandez2021natural} generates natural-language descriptions, MAIA~\citep{shaham2024multimodal} investigates units through a multimodal agent, and SemanticLens~\citep{dreyer2025mechanistic} labels them using CLIP. Such explanations require validation beyond inspecting top-activating examples~\citep{oikarinen2025evaluating, oikarinen2026beyond}. Moving beyond individual units, Net2Vec~\citep{fong2018net2vec} represents concepts as directions in activation space, and FALCON~\citep{kalibhat2023identifying} studies groups of features that jointly encode a concept. Closest to our work, DN-CBM~\citep{rao2024discover} learns SAE atoms from CLIP's pooled image embeddings, names them using a fixed word vocabulary, and fits a linear probe on their codes. Fixed semantic vocabularies can constrain concept specification, while pooled representations lack spatial localization. CityPedia uses masked visual exemplars to learn concept heads over spatial SAE codes, connecting analyst-defined concepts to both retrieval and grounding.

\paragraph{Sparse autoencoders for vision.}
Sparse autoencoders learn dictionaries of visual or linguistic features without semantic labels. They have yielded interpretable atoms in language models~\citep{bricken2023towards, huben2024sparse} and subsequently in CLIP and other VLMs, where atoms support interpretation and model steering~\citep{joseph2025steering, pach2026sparse}. Related work traces which image patches drive an atom~\citep{han2025causal}, learns shared representations across image and text~\citep{shen2026vl, kaushik2026decomposing, gu2026lucid, dhimoila2026cross}, or aligns features across models~\citep{nasiri2025sparc, thasarathan2025universal}. SAE codes also support concept-based similarity search~\citep{zaigrajew2025interpreting}, zero-shot classification~\citep{shen2026vl}, and cross-model retrieval~\citep{nasiri2025sparc}. PatchSAE~\citep{lim2025sparse} learns atoms from intermediate CLIP tokens and maps their activations to image patches to explain prompt-based adaptation. SegCompass~\citep{lu2026segcompass} uses a pretrained SAE to encode multimodal reasoning states into sparse features, which a learned codebook and slot mapper connect to segmentation masks. Studies of language-model SAEs show that individual atoms need not correspond to complete semantic concepts. Atoms can split as dictionaries grow~\citep{bricken2023towards}, absorb more general concepts~\citep{chanin2026absorption}, or decompose into combinations of atoms from smaller dictionaries~\citep{leask2025sparse}. Restrictive sparsity can also mix correlated directions~\citep{chanin2025sparse}. SAE variants modify activation selection through TopK~\citep{gao2025scaling} or BatchTopK~\citep{bussmann2024batchtopk}, and alter dictionary learning through nested reconstruction objectives~\citep{bussmann2025learning}, orthogonality penalties~\citep{korznikov2025ortsae}, atoms constrained to the data's convex hull~\citep{fel2025archetypal}, or structured sparsity across image patches~\citep{liao2026structured}. SAEBench~\citep{karvonen2025saebench} further shows that improvements in unsupervised proxy metrics do not reliably translate into better practical performance in language-model SAE evaluations. CityPedia focuses on concepts specified after archive encoding, learning sparse heads from masked visual exemplars to support retrieval and grounding on fixed, image-derived codes.

\section{CityPedia}
\label{sec:method}
\begin{figure*}[t]
  \centering
  \includegraphics[width=\linewidth]{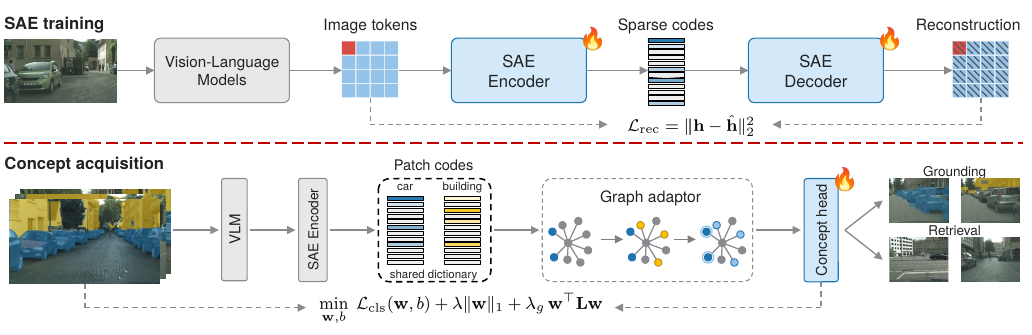}
\caption{\textbf{Method overview.}
(1) The SAE learns a shared dictionary by reconstructing tokens from a frozen VLM. Each bar represents an atom activation, with opacity denoting its magnitude and gray denoting zero. Red marks the class token.
(2) Blue car and yellow building masks provide patch-level supervision, including background, for fitting sparse concept heads on fixed patch codes. The graph adaptor uses atom co-occurrence in unlabeled training codes to regularize the head weights. The VLM and SAE remain frozen; only the heads are optimized. The acquired heads support grounding and retrieval. The Cityscapes retrieval images are illustrative examples.}
  \label{fig:pipeline}\label{fig:system-real}
\end{figure*}

\label{sec:method-setup}
Given a large urban image archive $\mathcal{X}$ and a target concept $c$, we consider two tasks: \emph{retrieval}, which ranks images containing $c$ ahead of others, and \emph{grounding}, which localizes $c$ within each image. The concept is specified by $B$ masked exemplars $\{(x_e,\mathbf{m}_e)\}_{e=1}^{B}$, where $\mathbf{m}_e$ is a binary mask marking the region of $c$ in image $x_e$. These visual examples can specify an object such as a school bus or a more complex concept such as a work zone with workers and equipment. CityPedia separates archive encoding from concept acquisition (Figure~\ref{fig:pipeline}): it first encodes each image once into sparse patch codes, then fits a head for each new concept on the fixed codes, using the exemplar masks as patch-level supervision. The resulting head supports both retrieval and grounding without rerunning the image encoder.

\subsection{Preliminary: Sparse Autoencoders}
\label{sec:prelim}

A sparse autoencoder (SAE) represents an input feature $\vh\in\R^{d}$ through a sparse code $\vz\in\R^{M}$ over a learned dictionary. In our setting, $\vh$ is a visual token from a frozen VLM. The SAE learns its dictionary without labels by reconstructing the input while encouraging sparse activations:
\begin{equation}
  \begin{aligned}
  \vz &= \phi\!\left(\mW_{\mathrm{enc}}\,(\vh-\vb_{\mathrm{dec}}) + \vb_{\mathrm{enc}}\right),\\
  \hat{\vh} &= \mW_{\mathrm{dec}}\,\vz + \vb_{\mathrm{dec}},
  \end{aligned}
  \label{eq:sae}
\end{equation}
where $\mW_{\mathrm{enc}}$ and $\mW_{\mathrm{dec}}$ are the encoder and decoder weights, $\vb_{\mathrm{enc}}$ and $\vb_{\mathrm{dec}}$ are their biases, and $\phi$ is a sparsifying nonlinearity. Each column of $\mW_{\mathrm{dec}}$ defines a learned direction, termed an \emph{atom}. Code $z_i$ measures its contribution to the reconstruction and atom $i$ is active when $z_i>0$.

ReLU-based SAEs use an $\ell_1$ penalty to encourage sparsity~\citep{bricken2023towards}. Alternatively, $\phi$ can implement TopK selection, retaining only the largest activations for each input~\citep{gao2025scaling}, or BatchTopK selection, which allocates active atoms across a batch during training~\citep{bussmann2024batchtopk}. Matryoshka SAEs additionally train nested prefixes of the dictionary to reconstruct the input~\citep{bussmann2025learning}. These variants share the same basic representation: sparse activations over a learned dictionary of atoms.

\subsection{Encoding the Visual Archive}
\label{sec:method-dictionary}

To support grounding, the stored representation must preserve the spatial correspondence between visual features and image regions. Following PatchSAE~\citep{lim2025sparse}, we extract spatial patch tokens from an intermediate block $\ell$ of a frozen VLM. Let $\mathcal{F}_{\ell}(x)$ denote the sequence of $P$ patch tokens for image $x\in\mathcal{X}$, with $\vh_p(x)=[\mathcal{F}_{\ell}(x)]_p$. The SAE encoder defined in Equation~\ref{eq:sae} maps each token to a sparse code:
\begin{equation}
  \vz_p(x)
  = \operatorname{Enc}_{\mathrm{SAE}}
    \!\left([\mathcal{F}_{\ell}(x)]_p\right),
  \qquad p=1,\dots,P.
  \label{eq:patch-encoding}
\end{equation}
The dictionary is shared across patches and images, so each image is represented by sparse activations over the same atoms, while each code retains its patch location. These codes are stored once and remain fixed for subsequent concept acquisition and querying.

The stored codes describe visual patterns, but do not directly specify the concepts of interest. In Figures~\ref{fig:failure-case} and~\ref{fig:public-atoms}, the atoms that contribute most to finding cars each cover only some cars or car parts. No single atom consistently captures the full concept. We therefore acquire each concept through a weighted combination of atoms, connecting the reusable patch representation to the target of analysis.

\subsection{Learning Sparse Concept Heads}
\label{sec:method-heads}

Given the reusable patch codes, we acquire a concept $c$ by fitting a sparse linear head, following the use of sparse linear readouts over SAE codes~\citep{rao2024discover}. The $B$ masked exemplars provide spatial supervision: each patch receives a target according to the fraction of its labeled area covered by the concept mask. The VLM and SAE remain fixed, and only the head is learned. For clarity, we omit the concept index below. A head $(\vw,b)$, with $\vw\in\R^{M}$, assigns patch $p$ of image $x$ the probability
\begin{equation}
  \pi_p(x)
  = \sigma\!\left(\vw^{\top}\vz_p(x)+b\right),
  \label{eq:concept-head}
\end{equation}
where $\sigma$ is the sigmoid. We use a class-balanced logistic loss $\mathcal{L}_{\mathrm{cls}}(\vw,b)$ on the exemplar patches (Appendix~\ref{app:implementation}). Its weights combine evidence from multiple atoms, linking the visual representation to the target concept.

\paragraph{Graph adaptor.}
\label{sec:method-graph}
A few exemplars may activate only some of the atoms relevant to a concept, leaving the others without direct supervision. The training corpus provides additional evidence about relationships between atoms. In particular, atoms selected by a head fit without the graph adaptor are neighbors in an atom co-occurrence graph more often than matched random sets (Table~\ref{tab:coselection} in Appendix~\ref{app:graph-adaptation}). We use this relationship as a prior when fitting the concept head: an edge between atoms $i$ and $j$ is weighted by their positive pointwise mutual information,
$\max\!\left(0,\log\frac{Nn_{ij}}{n_i n_j}\right)$,
where $N$ is the number of training patches, $n_i$ counts patches on which atom $i$ is active, and $n_{ij}$ counts patches on which both atoms are active. We then retain each atom's $\kappa$ strongest links and symmetrize the graph.

Let $\mL$ denote the graph's normalized Laplacian (Appendix~\ref{app:implementation}). With sparsity and graph regularization, the training objective is:
\begin{equation}
  \min_{\vw,b}\;
  \mathcal{L}_{\mathrm{cls}}(\vw,b)
  + \lambda\|\vw\|_1
  + \lambda_g\,\vw^{\top}\mL\vw.
  \label{eq:graph}
\end{equation}
The $\ell_1$ term encourages a sparse head, whose nonzero-weight atoms form the concept's \emph{entry}. The graph term encourages smooth coefficients over connected atoms~\citep{li2008network}, allowing an atom inactive on all exemplar patches to receive weight through its graph neighbors. The regularization strengths $\lambda$ and $\lambda_g$ are selected on a validation split, separately for grounding and retrieval (Section~\ref{sec:setup}). Setting $\lambda_g=0$ gives CityPedia without the graph adaptor.

\subsection{Querying the Visual Archive}
\label{sec:method-query}

An acquired concept head evaluates the stored patch codes through Equation~\ref{eq:concept-head}, producing a spatial map of concept probabilities without rerunning the VLM or SAE. For grounding, we mark patches whose probability exceeds a threshold $\tau$, yielding $G(x)=\{p:\pi_p(x)\ge\tau\}$. For retrieval, we aggregate the $m$ largest patch probabilities into an image-level score:
\begin{equation}
  s(x)=\frac{1}{m}\sum_{p\in\mathrm{top}_m(x)}\pi_p(x),
  \label{eq:retrieval}
\end{equation}
where $\mathrm{top}_m(x)$ contains the indices of the $m$ highest-scoring patches in image $x$. This aggregation focuses the score on the most responsive regions while drawing evidence from multiple patches. Images are ranked in descending order of $s(x)$. Algorithm~\ref{alg:retrieval} summarizes the procedure, and Section~\ref{sec:setup} specifies $\tau$ and $m$.

\paragraph{Composite queries.}
\label{sec:method-composite}
Concept heads produce spatial maps on the same patch grid, allowing their outputs to be combined into queries defined after archive encoding. Once the constituent concepts have been acquired, these combinations require no additional exemplar masks or head fitting. Restoring the concept indices, let $s_c(x)$ and $\pi_p^c(x)$ denote the image score and patch probability for concept $c$. For image-level co-occurrence of concepts $c_1$ and $c_2$, we use
\begin{equation}
  s_{c_1\land c_2}(x)
  =\min\!\left(s_{c_1}(x),s_{c_2}(x)\right).
  \label{eq:composite-cooccurrence}
\end{equation}
For spatial proximity, we construct a composite patch map:
\begin{equation}
  \psi_p(x)=\min\!\left(
    \pi_p^{c_1}(x),
    \max_{p'\in\mathcal{N}(p)}\pi_{p'}^{c_2}(x)
  \right),
  \label{eq:composite-spatial}
\end{equation}
where $\mathcal{N}(p)$ contains patch $p$ and its neighboring patches. Grounding and retrieval then apply the same thresholding and top-$m$ aggregation to this composite map. These operations reuse the stored information to answer new questions about concept co-occurrence and spatial relationships.

\begin{algorithm}[t]
\caption{Grounding and retrieval from stored codes.}
\label{alg:retrieval}
\begin{algorithmic}[1]
\REQUIRE Codes $\vz_p(x)$, head $(\vw,b)$, $\tau$, $m$
\ENSURE Marked patches $G(x)$, ranked $\mathcal{X}$
\FOR{$x\in\mathcal{X}$}
  \STATE $\pi_p(x)\gets\sigma(\vw^\top\vz_p(x)+b),\quad \forall p$
  \STATE $G(x)\gets\{p:\pi_p(x)\ge\tau\}$
  \hfill$\triangleright$ grounding
  \STATE $s(x)\gets\frac{1}{m}
    \sum_{p\in\mathrm{top}_m(x)}\pi_p(x)$
  \hfill$\triangleright$ retrieval
\ENDFOR
\RETURN $\{G(x)\}$, $\mathcal{X}$ ranked by decreasing $s(x)$
\end{algorithmic}
\end{algorithm}

\begingroup
\setlength{\textfloatsep}{12pt plus 2pt minus 4pt}
\section{Experiments}\label{sec:results}
\subsection{Implementation Details}
\label{sec:setup}
\label{sec:setup-data}
\label{sec:setup-baselines}
\label{sec:setup-metrics}

\begin{table*}[t]
  \hypersetup{citecolor=black}
  \definecolor{cOursS1}{HTML}{D4EBFF}\definecolor{cOursS2}{HTML}{95C3E9}
  \renewcommand{\placeholder}[1]{#1}\caption{\textbf{Grounding and retrieval on public benchmarks.}
Dark and light fills mark the best and second-best results per column, and italics indicate zero-shot retrieval.
\dag{} denotes our DN-CBM-style implementation, \ddag{} denotes argmax over heads without the graph adaptor, and \S{} marks the IoU upper bound excluded from ranking.
-- indicates inapplicable entries.}
  \label{tab:public-main}
  \centering
  \footnotesize
  \setlength{\tabcolsep}{4pt}
  \begin{tabular}{@{}l*{12}{>{\columncolor{white}[1.5pt][1.5pt]}c}}
    \toprule
     & \multicolumn{4}{c}{TSP6K} & \multicolumn{4}{c}{Cityscapes} & \multicolumn{4}{c}{BDD100K} \\
    \cmidrule(lr){2-5} \cmidrule(lr){6-9} \cmidrule(lr){10-13}
     & \multicolumn{2}{c}{Grounding} & \multicolumn{2}{c}{Retrieval} & \multicolumn{2}{c}{Grounding} & \multicolumn{2}{c}{Retrieval} & \multicolumn{2}{c}{Grounding} & \multicolumn{2}{c}{Retrieval} \\
    \cmidrule(lr){2-3} \cmidrule(lr){4-5} \cmidrule(lr){6-7} \cmidrule(lr){8-9} \cmidrule(lr){10-11} \cmidrule(lr){12-13}
    Method & IoU & Recall & Single & Composite & IoU & Recall & Single & Composite & IoU & Recall & Single & Composite \\
    \midrule
    GT at patch resolution\S{} & \placeholder{0.478} & \placeholder{0.679} & -- & -- & \placeholder{0.599} & \placeholder{0.761} & -- & -- & \placeholder{0.641} & \placeholder{0.777} & -- & -- \\
    \midrule
    Random & -- & -- & 0.821 & \placeholder{0.602} & -- & -- & 0.632 & \placeholder{0.656} & -- & -- & 0.500 & \placeholder{0.399} \\
    Zero-shot~\cite{radford2021learning} & -- & -- & \textit{0.849} & \textit{\placeholder{0.615}} & -- & -- & \cellcolor{cOursS1}\textit{0.716} & \textit{\placeholder{0.691}} & -- & -- & \cellcolor{cOursS1}\textit{0.561} & \cellcolor{cOursS1}\textit{\placeholder{0.488}} \\
    \midrule
    DN-CBM-style\dag{}~\cite{rao2024discover} & -- & -- & \placeholder{0.838} & \placeholder{0.615} & -- & -- & \placeholder{0.659} & \placeholder{0.681} & -- & -- & \placeholder{0.527} & \placeholder{0.443} \\
    PatchSAE~\citep{lim2025sparse}, best atom & \cellcolor{cOursS1}\placeholder{0.102} & \cellcolor{cOursS1}\placeholder{0.135} & \placeholder{0.785} & \cellcolor{cOursS1}\placeholder{0.633} & \placeholder{0.098} & \placeholder{0.125} & \placeholder{0.595} & \cellcolor{cOursS1}\placeholder{0.699} & \placeholder{0.076} & \placeholder{0.087} & \placeholder{0.517} & \placeholder{0.422} \\
    PatchSAE~\citep{lim2025sparse}, argmax\ddag{} & \placeholder{0.095} & \placeholder{0.128} & \cellcolor{cOursS1}\placeholder{0.851} & \placeholder{0.626} & \cellcolor{cOursS1}\placeholder{0.147} & \cellcolor{cOursS1}\placeholder{0.191} & \placeholder{0.661} & \placeholder{0.688} & \cellcolor{cOursS1}\placeholder{0.122} & \cellcolor{cOursS1}\placeholder{0.170} & \placeholder{0.502} & \placeholder{0.410} \\
    \cmidrule{1-13}
    \textbf{CityPedia} (ours) & \cellcolor{cOursS2!85}\placeholder{0.231} & \cellcolor{cOursS2!85}\placeholder{0.428} & \cellcolor{cOursS2!85}\placeholder{0.912} & \cellcolor{cOursS2!85}\placeholder{0.732} & \cellcolor{cOursS2!85}\placeholder{0.271} & \cellcolor{cOursS2!85}\placeholder{0.452} & \cellcolor{cOursS2!85}\placeholder{0.739} & \cellcolor{cOursS2!85}\placeholder{0.778} & \cellcolor{cOursS2!85}\placeholder{0.216} & \cellcolor{cOursS2!85}\placeholder{0.405} & \cellcolor{cOursS2!85}\placeholder{0.583} & \cellcolor{cOursS2!85}\placeholder{0.569} \\
    \bottomrule
  \end{tabular}
\end{table*}

\paragraph{Dataset preparation.}
We evaluate on Cityscapes~\citep{cordts2016cityscapes}, TSP6K~\citep{jiang2024traffic},  and BDD100K~\citep{yu2020bdd100k}, with dense annotations for 19, 21, and 19 classes, respectively. We reserve approximately 10\% of each official training set for hyperparameter selection, keeping groups intact, and use the official validation sets for testing. Each class defines a concept. For each exemplar draw, all classes use masks from the same $B$ randomly selected training images.

\paragraph{Training.}
Our default VLM backbone is CLIP ViT-L/14~\citep{radford2021learning} with $224\times224$ inputs. We train a TopK SAE~\citep{gao2025scaling} using $M=16{,}384$ atoms (16$\times$ expansion factor) and $k=32$ active atoms per token. Main results use $B=10$. Unless otherwise stated, we perform three independent SAE training runs, each paired with three random exemplar draws for fitting concept heads. SAE-based grounding and retrieval metrics are averaged over the resulting nine combinations. Head regularization is selected on the validation split separately for grounding and retrieval, with $\tau=0.5$ and $m=4$ for default querying. The backbone comparison uses $B=30$, adding SigLIP~\citep{zhai2023sigmoid}, PE-Core~\citep{bolya2026perception}, and Qwen3-VL-Embedding (Qwen3-VL-Emb)~\citep{li2026qwen3}. Full training and preprocessing settings are given in Appendix~\ref{app:implementation}.

\paragraph{Baselines.}
Zero-shot retrieval scores text queries against the same VLM's pooled image embeddings, using no masks and providing no spatial map. Our DN-CBM-style probe~\citep{rao2024discover} uses an output-embedding SAE and image-level labels from the same $B$ exemplar images. For the PatchSAE~\citep{lim2025sparse} baselines, the best-atom baseline selects one atom per class by exemplar-patch average precision, chooses its threshold by exemplar IoU, and ranks images by its top-$m$ activations. The argmax baseline uses heads fitted without the graph adaptor, assigns each patch to its highest-scoring class, and ranks images by the resulting class share. We additionally evaluate label-free patch-level text scoring in the style of MaskCLIP~\citep{zhou2022extract}. Additional baseline and composite scoring rules are provided in Appendices~\ref{app:metrics} and~\ref{app:implementation}.

\begin{figure}[t]
  \centering
  \includegraphics[width=\linewidth]{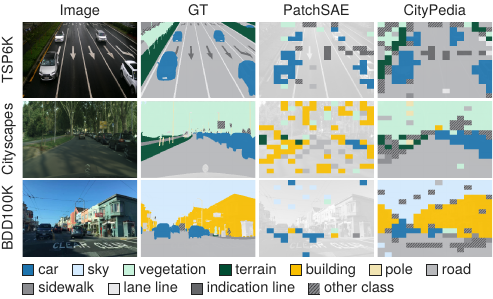}
\caption{\textbf{Qualitative grounding results.}
CityPedia captures more coherent concept regions than the best-atom PatchSAE baseline in these selected examples.}
  \label{fig:public-grounding}
\end{figure}

\paragraph{Metrics.}
Grounding is measured by macro IoU, computed by pooling pixel intersections and unions across test images for each class before averaging over classes. We also report pixel recall, which does not penalize extra predicted area, and the best achievable patch-grid IoU given the annotations. Retrieval is measured by mAP over single-class and spatial composite queries defined in Section~\ref{sec:method-composite}. The Random baseline reports mean query prevalence. Full metric definitions are illustrated in Appendix~\ref{app:metrics}.

\begin{figure}[t]
  \centering
  \includegraphics[width=\linewidth]{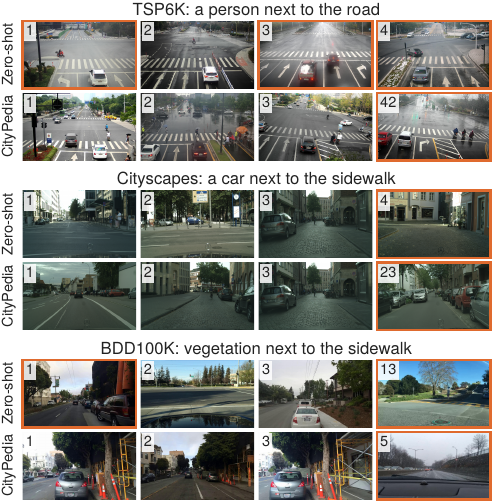}
\caption{\textbf{Qualitative composite retrieval results.} CityPedia retrieves more correct images before the first error than zero-shot CLIP in these selected examples. Orange marks incorrect results.}
  \label{fig:composite-examples}
\end{figure}

\subsection{Grounding and Retrieval}
\label{sec:results-main}

\paragraph{Grounding.}
CityPedia improves concept localization over the best-atom and argmax readouts on all three datasets (Table~\ref{tab:public-main}). With $B=10$, it achieves 0.216--0.271 macro IoU, approximately twice the stronger of these baselines on each dataset, with more than twice their pixel recall. The selected examples in Figure~\ref{fig:public-grounding} illustrate the resulting spatial coverage. Figure~\ref{fig:public-atoms} further shows how the car head combines atoms that individually cover only some cars or car parts, consistent with the observation motivating our concept readout. Grounding improves further with $B=30$ (see Table~\ref{tab:public-main-30} in Appendix~\ref{app:grounding-retrieval}). Spatial precision remains constrained by the patch grid, and Section~\ref{sec:results-ablation} examines the effect of increasing its resolution.

\paragraph{Single-class retrieval.}
CityPedia retrieves above zero-shot retrieval from CLIP's pooled output embedding on every dataset, gaining 0.022--0.063 mAP with $B=10$ (Table~\ref{tab:public-main}). These gains persist with $B=30$ (Table~\ref{tab:public-main-30} in Appendix~\ref{app:grounding-retrieval}). The DN-CBM-style probe remains below zero-shot retrieval, while the best-atom and argmax readouts also rank below CityPedia. This comparison uses masked exemplars for CityPedia and class names alone for zero-shot retrieval. Label-free patch-level text scoring in the style of MaskCLIP~\citep{zhou2022extract} (the raw Patch-text cosine row in Table~\ref{tab:text-probing} in Appendix~\ref{app:text-queries}) exceeds CityPedia's single-class retrieval on Cityscapes and BDD100K at $B=10$, but performs below it in grounding and composite retrieval. The relative advantage therefore depends on the task and the representation used by the baseline.

\paragraph{Composite retrieval.}
The stored patch maps support spatial queries by composing acquired concepts using the rule in Section~\ref{sec:method-composite}. For queries of the form ``$c_1$ next to $c_2$'', CityPedia exceeds the strongest baseline by \placeholder{0.079--0.099} mAP across the three datasets (Table~\ref{tab:public-main}). This demonstrates the utility of retaining spatial concept evidence for queries defined after encoding. Figure~\ref{fig:composite-examples} presents selected retrieval examples. In the illustrative comparison, CityPedia's first error occurs later than zero-shot retrieval's on 8 of the 10 queries with fitted heads (Appendix~\ref{app:grounding-retrieval}).

\begin{figure}[t]
  \centering
  \includegraphics[width=\linewidth]{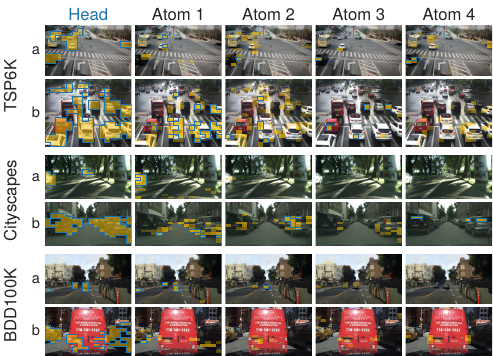}
\caption{\textbf{A concept head combines complementary atom responses.}
The car head without the graph adaptor combines atoms that individually cover only some cars or car parts. The four atoms shown contribute most on car patches.}
  \label{fig:public-atoms}
\end{figure}

\begin{table}[t]
  \hypersetup{citecolor=black}
  \definecolor{cOursS1}{HTML}{D4EBFF}\definecolor{cOursS2}{HTML}{95C3E9}
  \renewcommand{\placeholder}[1]{#1}\caption{\textbf{Ablation study.}
Both sparse regularization and the graph adaptor improve the $\ell_2$-regularized head, and their combination achieves the highest grounding IoU and retrieval mAP.
Rows without an $\ell_1$ checkmark use $\ell_2$ regularization.}
  \label{tab:ablation-main}
  \centering
  \footnotesize
  \setlength{\tabcolsep}{2pt}
  \begin{tabular}{@{}ccc*{4}{>{\columncolor{white}[1.5pt][1.5pt]}c}}
    \toprule
     &  &  & \multicolumn{2}{c}{Grounding} & \multicolumn{2}{c}{Retrieval} \\
    \cmidrule(lr){4-5} \cmidrule(lr){6-7}
    Head & $\ell_1$ & Graph & IoU & Recall & Single & Composite \\
    \midrule
    $\checkmark$ &  &  & \placeholder{0.184} & \placeholder{0.311} & \placeholder{0.894} & \placeholder{0.698} \\
    $\checkmark$ & $\checkmark$ &  & \placeholder{0.206} & \cellcolor{cOursS2!85}\placeholder{0.434} & \placeholder{0.901} & \placeholder{0.703} \\
    $\checkmark$ &  & $\checkmark$ & \cellcolor{cOursS1}\placeholder{0.209} & \placeholder{0.413} & \cellcolor{cOursS1}\placeholder{0.905} & \cellcolor{cOursS1}\placeholder{0.729} \\
    $\checkmark$ & $\checkmark$ & $\checkmark$ & \cellcolor{cOursS2!85}\placeholder{0.231} & \cellcolor{cOursS1}\placeholder{0.428} & \cellcolor{cOursS2!85}\placeholder{0.912} & \cellcolor{cOursS2!85}\placeholder{0.732} \\
    \bottomrule
  \end{tabular}
\end{table}

\begin{figure}[t]
  \centering
  \includegraphics[width=\linewidth]{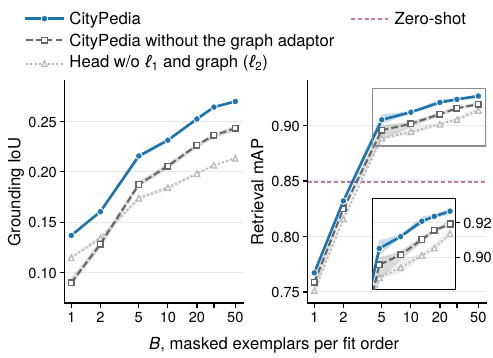}
\caption{\textbf{More exemplars improve grounding and retrieval.}
Performance continues to improve across the tested exemplar counts, with the graph adaptor consistently benefiting both tasks. Curves show means, and bands indicate ranges across training runs.}
  \label{fig:exemplar-sweep}
\end{figure}

\subsection{Analysis and Ablations}
\label{sec:results-ablation}
\label{sec:results-activations}
\label{sec:results-quality}
\label{sec:results-cost}

We conduct the component, exemplar-count, and sparse-code budget analyses on TSP6K, as its surveillance viewpoint most closely matches the NYC camera archive studied in Section~\ref{sec:discoveries}. Comparisons across VLM backbones and SAE families additionally cover Cityscapes and BDD100K.

\paragraph{Contributions of the head and graph.}
Table~\ref{tab:ablation-main} examines the concept readout. An $\ell_2$-regularized head already improves grounding over the best single atom, reaching 0.184 macro IoU compared with 0.102 in Table~\ref{tab:public-main}, supporting the use of weighted atom combinations. Sparse regularization and the graph adaptor each provide further gains, with the full head reaching 0.231 macro IoU. The graph adaptor accounts for most of the improvement in composite retrieval, indicating its particular value when concept maps are composed spatially. The full head achieves the highest IoU and single-class and composite mAP among the tested configurations, although pixel recall is slightly higher without the graph adaptor.

\paragraph{Learning from few exemplars.}
Figure~\ref{fig:exemplar-sweep} shows that mean grounding and retrieval performance continue to improve as $B$ increases from 1 to 50. Thirty masked exemplars correspond to approximately 1\% of the training split, providing a small supervised set for learning concept heads over the fixed archive codes. With five exemplars, all three head variants already exceed zero-shot retrieval. The graph adaptor improves both tasks over the sparse head without it at every tested exemplar count, with the largest grounding gain at $B=1$. This supports using corpus-level atom relationships when direct visual supervision is limited. With only one or two exemplars, the $\ell_2$ head grounds better than the sparse head without the graph adaptor, indicating that sparse regularization alone is not uniformly beneficial at the smallest supervision budgets.

\begin{table}[t]
  \hypersetup{citecolor=black}
  \definecolor{cOursS1}{HTML}{D4EBFF}\definecolor{cOursS2}{HTML}{95C3E9}
  \renewcommand{\placeholder}[1]{#1}\caption{\textbf{Retrieval and grounding favor different backbones.}
Across all three datasets, Qwen3-VL-Emb achieves the highest single-class and composite mAP, while CLIP achieves the highest grounding IoU.
PE-Core also performs strongly in retrieval.
Italic entries show zero-shot retrieval with the same backbone.}
  \label{tab:backbone-budget}
  \centering
  \footnotesize
  \setlength{\tabcolsep}{2.5pt}
  \begin{tabular}{@{}l*{6}{>{\columncolor{white}[1.5pt][1.5pt]}c}@{}}
    \toprule
    & \multicolumn{2}{c}{Grounding} & \multicolumn{2}{c}{Retrieval} & \multicolumn{2}{c}{Zero-shot retrieval} \\
    \cmidrule(lr){2-3} \cmidrule(lr){4-5} \cmidrule(lr){6-7}
    Backbone & IoU & Recall & Single & Composite & Single & Composite \\
    \midrule
    \rowcolor{black!6}[0pt][\tabcolsep]\multicolumn{7}{@{}l}{\textbf{TSP6K}} \\
    CLIP & \cellcolor{cOursS2!85}\placeholder{0.264} & \cellcolor{cOursS1}\placeholder{0.455} & \placeholder{0.923} & \cellcolor{cOursS1}\placeholder{0.748} & \textit{0.849} & \textit{\placeholder{0.615}} \\
    SigLIP & \placeholder{0.230} & \placeholder{0.437} & \placeholder{0.918} & \placeholder{0.737} & \textit{0.846} & \textit{\placeholder{0.641}} \\
    PE-Core & \cellcolor{cOursS1}\placeholder{0.243} & \cellcolor{cOursS2!85}\placeholder{0.464} & \cellcolor{cOursS1}\placeholder{0.925} & \cellcolor{cOursS1}\placeholder{0.748} & \textit{0.878} & \textit{\placeholder{0.635}} \\
    Qwen3-VL-Emb & \placeholder{0.210} & \placeholder{0.449} & \cellcolor{cOursS2!85}\placeholder{0.927} & \cellcolor{cOursS2!85}\placeholder{0.766} & \textit{0.870} & \textit{\placeholder{0.668}} \\
    \midrule
    \rowcolor{black!6}[0pt][\tabcolsep]\multicolumn{7}{@{}l}{\textbf{Cityscapes}} \\
    CLIP & \cellcolor{cOursS2!85}\placeholder{0.298} & \cellcolor{cOursS2!85}\placeholder{0.527} & \placeholder{0.775} & \placeholder{0.798} & \textit{0.716} & \textit{\placeholder{0.691}} \\
    SigLIP & \cellcolor{cOursS1}\placeholder{0.280} & \placeholder{0.494} & \placeholder{0.786} & \placeholder{0.795} & \textit{0.701} & \textit{\placeholder{0.710}} \\
    PE-Core & \placeholder{0.279} & \placeholder{0.493} & \cellcolor{cOursS1}\placeholder{0.797} & \cellcolor{cOursS1}\placeholder{0.806} & \textit{0.769} & \textit{\placeholder{0.706}} \\
    Qwen3-VL-Emb & \placeholder{0.231} & \cellcolor{cOursS1}\placeholder{0.502} & \cellcolor{cOursS2!85}\placeholder{0.823} & \cellcolor{cOursS2!85}\placeholder{0.823} & \textit{0.784} & \textit{\placeholder{0.734}} \\
    \midrule
    \rowcolor{black!6}[0pt][\tabcolsep]\multicolumn{7}{@{}l}{\textbf{BDD100K}} \\
    CLIP & \cellcolor{cOursS2!85}\placeholder{0.249} & \cellcolor{cOursS1}\placeholder{0.495} & \placeholder{0.627} & \placeholder{0.620} & \textit{0.561} & \textit{\placeholder{0.488}} \\
    SigLIP & \placeholder{0.221} & \cellcolor{cOursS2!85}\placeholder{0.510} & \placeholder{0.616} & \placeholder{0.623} & \textit{0.582} & \textit{\placeholder{0.531}} \\
    PE-Core & \cellcolor{cOursS1}\placeholder{0.223} & \placeholder{0.487} & \cellcolor{cOursS1}\placeholder{0.633} & \cellcolor{cOursS1}\placeholder{0.629} & \textit{0.631} & \textit{\placeholder{0.516}} \\
    Qwen3-VL-Emb & \placeholder{0.186} & \placeholder{0.422} & \cellcolor{cOursS2!85}\placeholder{0.681} & \cellcolor{cOursS2!85}\placeholder{0.675} & \textit{0.611} & \textit{\placeholder{0.486}} \\
    \bottomrule
  \end{tabular}
\end{table}

\paragraph{VLM backbones and SAE families.}
With $B=30$, CityPedia's retrieval exceeds the corresponding zero-shot baseline on every backbone and dataset for both single-class and composite queries (Table~\ref{tab:backbone-budget}). The advantage is small for PE-Core single-class retrieval on BDD100K and does not hold for every individual training run in that setting. Backbone rankings differ between tasks: Qwen3-VL-Emb achieves the highest single-class and composite mAP on all three datasets, with PE-Core also among the strongest retrieval backbones, whereas CLIP achieves the highest grounding IoU. This pattern may reflect differences in the balance between semantic abstraction and spatial detail in the sampled representations, although architecture, pretraining, and feature-extraction layers also vary, preventing a direct attribution to model scale or this proposed mechanism. Additional comparisons with BatchTopK~\citep{bussmann2024batchtopk} and Matryoshka~\citep{bussmann2025learning} show task-dependent trade-offs, detailed in Tables~\ref{tab:arch-backbone} and~\ref{tab:arch-k32} in Appendix~\ref{app:sae-families}.

\begin{table}[t]
  \hypersetup{citecolor=black}
  \definecolor{cOursS1}{HTML}{D4EBFF}\definecolor{cOursS2}{HTML}{95C3E9}
  \renewcommand{\placeholder}[1]{#1}\caption{\textbf{Spatial resolution matters more for grounding.}
Allocating the same number of active coefficients to a denser patch grid improves grounding, while retrieval changes comparatively little.
The budget is $P\times k$, and \dag{} marks the default grid and sparsity.}
  \label{tab:grid-main}
  \centering
  \footnotesize
  \setlength{\tabcolsep}{3pt}
  \begin{tabular}{@{}ccc*{4}{>{\columncolor{white}[1.5pt][1.5pt]}c}}
    \toprule
    &  &  & \multicolumn{2}{c}{Grounding} & \multicolumn{2}{c}{Retrieval} \\
    \cmidrule(lr){4-5} \cmidrule(lr){6-7}
    \shortstack{Sparse-code\\budget} & Patches & $k$ & IoU & Recall & Single & Composite \\
    \midrule
    \smash{\raisebox{-0.5\normalbaselineskip}{4{,}096}} & 256 & 16 & \placeholder{0.259} & \placeholder{0.444} & \placeholder{0.921} & \placeholder{0.740} \\
     & 1{,}024 & 4 & \cellcolor{cOursS1}\placeholder{0.314} & \cellcolor{cOursS2!85}\placeholder{0.517} & \cellcolor{cOursS2!85}\placeholder{0.932} & \placeholder{0.744} \\
    \midrule
    \smash{\raisebox{-0.5\normalbaselineskip}{8{,}192}} & 256 & \phantom{\dag{}}32\dag{} & \placeholder{0.264} & \placeholder{0.455} & \placeholder{0.923} & \cellcolor{cOursS1}\placeholder{0.748} \\
     & 1{,}024 & 8 & \cellcolor{cOursS2!85}\placeholder{0.324} & \cellcolor{cOursS1}\placeholder{0.515} & \cellcolor{cOursS1}\placeholder{0.931} & \cellcolor{cOursS2!85}\placeholder{0.751} \\
    \bottomrule
  \end{tabular}
\end{table}

\paragraph{Trade-off between spatial resolution and activation sparsity.}
Table~\ref{tab:grid-main} examines how a fixed $P\times k$ budget can be allocated between more spatial patches and more active atoms per patch. All configurations use $B=30$ masked exemplars. Query aggregation and composite neighborhoods are adjusted with resolution (Appendix~\ref{app:implementation}). Allocating this budget to more patches improves grounding more than allocating it to more active atoms per patch. At a budget of 8{,}192 coefficients, increasing the grid from 256 to 1{,}024 patches raises macro IoU from 0.264 to 0.324, while retrieval changes comparatively little. This task difference is consistent with the query procedure: retrieval aggregates a few highly responsive regions, whereas grounding must recover the spatial extent of a concept. Within the tested settings, denser spatial sampling therefore offers a more effective use of the sparse-code budget for grounding.

\endgroup

\begingroup
\makeatletter
\patchcmd{\paragraph}{3.25ex \@plus1ex \@minus.2ex}{1.5ex \@plus.2ex \@minus.2ex}{}{\PackageError{citypedia}{Could not adjust case-study paragraph spacing}{Check the paragraph definition.}}
\makeatother
\section{Application on NYC Traffic Cameras}\label{sec:discoveries}
\begin{figure*}[t]
  \centering
  \includegraphics[width=\linewidth]{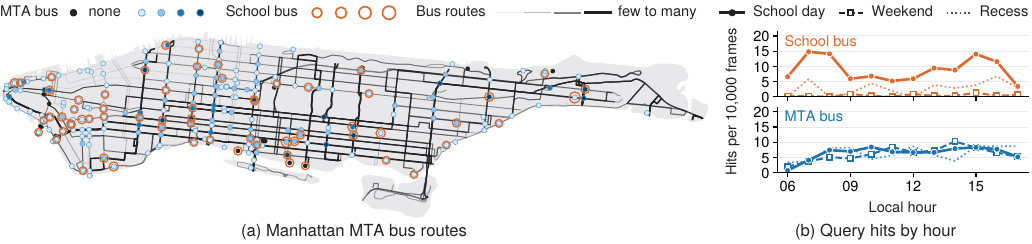}
\caption{\textbf{Transit query patterns align with bus routes and the school calendar.}
(a) Camera colors show MTA bus query shares, rings count school bus frames among the top 300 results, and darker route lines indicate more weekday trips.
(b) Hourly hit rates per 10{,}000 frames show school bus (top) and MTA bus (bottom) patterns across school days, weekends, and winter recess, using the top 1{,}000 results per query.
These patterns summarize query rankings rather than exhaustive vehicle counts.}
  \label{fig:nyc-boroughs}
  \label{fig:bus-calendar}
\end{figure*}

\begin{table}[t]
  \hypersetup{citecolor=black}
  \definecolor{cOursS1}{HTML}{D4EBFF}\definecolor{cOursS2}{HTML}{95C3E9}
  \renewcommand{\placeholder}[1]{#1}\caption{\textbf{Retrieval on the NYC benchmark.} CityPedia achieves higher macro AP than all four zero-shot VLM baselines for both single-class and same-frame composite queries.
Dark and light fills mark the best and second-best results within each row.}
  \label{tab:nyc-retrieval}
  \centering
  \footnotesize
  \setlength{\tabcolsep}{4pt}
  \begin{tabular}{@{}l*{5}{>{\columncolor{white}[1.5pt][1.5pt]}c}}
    \toprule
    Retrieval & \textbf{CityPedia} & CLIP & SigLIP & PE-Core & Qwen3-VL-Emb \\
    \midrule
    \emph{Single} & \cellcolor{cOursS2!85}\placeholder{0.709} & \placeholder{0.335} & \placeholder{0.399} & \cellcolor{cOursS1}\placeholder{0.545} & \placeholder{0.524} \\
    \emph{Composite} & \cellcolor{cOursS2!85}\placeholder{0.674} & \placeholder{0.335} & \placeholder{0.486} & \placeholder{0.522} & \cellcolor{cOursS1}\placeholder{0.562} \\
    \bottomrule
  \end{tabular}
\end{table}

We test CityPedia on a large-scale NYC traffic camera archive to examine whether the stored representation supports verifiable real-world urban analysis. We compare spatial and temporal query patterns with external records and investigate questions defined with stored atoms, without rerunning the image encoder.

\paragraph{Archive and protocol.}\label{sec:setup-nyc}\label{sec:setup-annotation}

The main archive contains 3{,}795{,}916 frames from 946 public NYC traffic cameras, collected in February and March 2023.\footnote{NYC DOT real-time traffic cameras, \url{https://www.nyc.gov/html/dot/html/motorist/atis.shtml}.} We encode it once using frozen CLIP patch features and a TopK SAE trained without labels on imagery from 100 other cameras. The transit analyses use a daytime subset of 678 cameras. The archive-level case studies use these two months, except for the work-zone query, which additionally searches imagery from 16 further months encoded with the same VLM and SAE. For quantitative retrieval evaluation, we construct an in-house NYC benchmark of 3{,}258 frames from 200 four-hour sequences, annotated with machine pseudo-labels produced by GPT-6 Astra, with manual checks of label accuracy. Concept heads are fitted using SAM~3 pseudo-masks~\citep{carion2026sam} on 400 separate frames and evaluated on the benchmark's 2{,}626 test frames from 160 sequences. Separately, human experts inspect retrieved archive frames with the result source hidden. These judgments assess the returned visual evidence and are reported separately from benchmark AP. Details of the benchmark and human-review protocol are provided in Appendix~\ref{app:implementation}.

\paragraph{Retrieval on the NYC benchmark.}
CityPedia outperforms zero-shot retrieval with all four VLMs across 10 object queries and 3 composite queries requiring two objects in the same frame (Table~\ref{tab:nyc-retrieval}). It achieves macro AP of 0.709 and 0.674, respectively, exceeding the strongest zero-shot baseline by 0.164 and 0.112. The composite results show that the acquired concept heads remain useful beyond individual-object retrieval, supporting co-occurrence queries through combinations of their image scores. The test frames had been used during earlier development.

\edef\CityPediaSavedTextfloatsep{\the\textfloatsep}
\setlength{\textfloatsep}{0pt}
\AddToHookNext{shipout/after}{\global\textfloatsep=\CityPediaSavedTextfloatsep\relax}
\begin{figure}[!t]
  \captionsetup{skip=9pt}
  \centering
  \includegraphics[width=\linewidth]{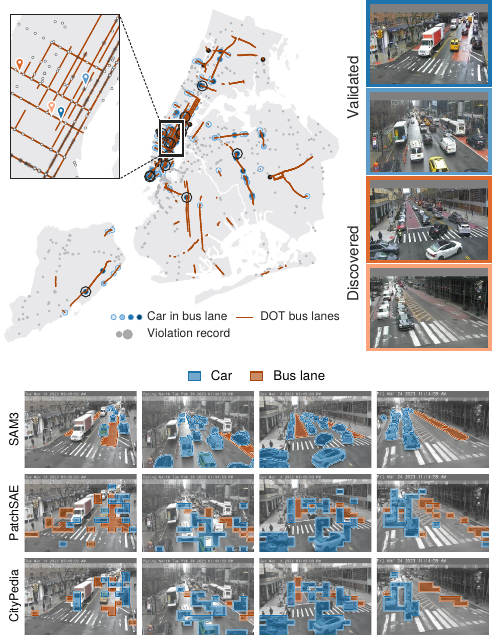}
\caption{\textbf{Retrieving and grounding cars in bus lanes.}
Top: darker camera markers indicate a higher proportion of each camera's frames among the top 30{,}000 results for the car-in-bus-lane query. Rings mark cameras with manually confirmed matches, and lines show current NYC DOT bus lanes. Matching pins and frame borders link locations to examples.
Validated and Discovered indicate whether a nearby same-day enforcement record exists, without confirming the depicted vehicle.
Bottom: car (blue) and bus-lane (orange) maps compare zero-shot SAM~3, individual PatchSAE atoms, and CityPedia heads fitted separately for this grounding comparison.
The spatial query is defined after archive encoding and evaluated on the stored codes.}
  \label{fig:nyc-composites}
\end{figure}

\paragraph{Spatial correspondence with bus routes.}
Manual inspection confirmed MTA buses in all 30 reviewed high-ranking results (Table~\ref{tab:nyc-studies} in Appendix~\ref{app:nyc-studies}). Beyond these individual matches, the spatial distribution of query results aligns with official bus routes. Figure~\ref{fig:nyc-boroughs}a overlays camera-level query shares in Manhattan\footnote{Borough outlines: NYC Department of City Planning, Borough Boundaries, NYC Open Data, \url{https://data.cityofnewyork.us/City-Government/Borough-Boundaries/gthc-hcne}.} with MTA route records.\footnote{MTA static GTFS bus feeds, \url{https://www.mta.info/developers}, using archived versions from spring 2023 and fall 2022 for MTA Bus Company.} Cameras near recorded routes tend to have higher query shares, providing external geographic corroboration of the retrieved visual evidence. Additional camera-level validation using randomly selected frames is reported in Appendix~\ref{app:nyc-studies}.

\paragraph{Temporal correspondence with the school calendar.}
All 30 manually reviewed high-ranking school bus results were confirmed as correct (Table~\ref{tab:nyc-studies} in Appendix~\ref{app:nyc-studies}). Across this daytime subset, school bus query hits also follow the NYC school calendar.\footnote{NYC Department of Education, school year calendar 2022--23, \url{https://www.schools.nyc.gov/docs/default-source/default-document-library/parent-facing-calendar-2022-23}.} They show morning and afternoon peaks on school days, fall to near zero on weekends, and decrease during winter recess (Figure~\ref{fig:bus-calendar}b). MTA bus hits remain comparatively stable across these day types, providing a reference for the school-related pattern. Together, the manually checked results and their correspondence with external records illustrate how queries over stored codes support verifiable analyses of urban activity in noisy, real-world camera imagery.

\subsection{New questions over a reusable archive}
CityPedia supports new spatial questions without re-encoding the archive. To find cars in bus lanes, we evaluate an existing car head, fitted without the graph adaptor, within a lane region defined post hoc from hand-marked frames. This query requires car evidence inside the lane region and operates on the stored sparse codes. Manual inspection identified non-bus vehicles in bus lanes in 28 of the top 100 results, compared with 2 of 100 for zero-shot CLIP retrieval (Figure~\ref{fig:nyc-composites}, top). The map relates these results to the current NYC DOT bus-lane layer,\footnote{NYC DOT, Bus Lanes, Local Streets, NYC Open Data, \url{https://data.cityofnewyork.us/Transportation/Bus-Lanes-Local-Streets/ycrg-ses3}.} while nearby enforcement records offer location-level corroboration.\footnote{NYC Department of Finance, Parking Violations Issued, Fiscal Year 2023, NYC Open Data, \url{https://data.cityofnewyork.us/City-Government/Parking-Violations-Issued-Fiscal-Year-2023/869v-vr48}.} These records do not confirm the depicted vehicle or establish a violation, since a frame cannot determine whether a vehicle is turning or otherwise authorized. The lower panel separately illustrates car and bus-lane grounding with zero-shot SAM~3~\citep{carion2026sam}, individual PatchSAE atoms, and CityPedia heads fitted for that comparison.

The same representation supports additional concepts as archive coverage expands. A work-zone query uses the mean sparse code of five example regions to search 16 further months encoded with the same frozen VLM and SAE. After retaining one result per camera, manual inspection confirmed work zones in all 40 highest-ranked results (Figure~\ref{fig:nyc-workzone-map} in Appendix~\ref{app:nyc-studies}). The review list was defined after inspecting earlier retrievals, so this result serves as an exploratory demonstration. Together, these cases illustrate how the initial encoding supports further analysis as both questions and footage accumulate: each frame is encoded once, while subsequent queries reuse the sparse codes to retrieve visual evidence that can be inspected and related to external records.

\par
\endgroup

\section{Conclusion}\label{sec:conclusion}
\paragraph{Implications.} City-scale visual analysis must accommodate both accumulating footage and questions that emerge after collection. Reusable spatial representations allow analysts to investigate new questions without repeatedly encoding the archive, while grounding provides visual evidence for inspection and comparison with external urban records.

\paragraph{Limitations.} CityPedia's grounding remains constrained by the spatial resolution of the frozen VLM's patch tokens. Retrieval and localization of new concepts also depend on whether the frozen VLM features and sparse codes retain the relevant visual information.

\paragraph{Summary.} We introduced CityPedia, which encodes urban imagery once into reusable sparse patch codes. Sparse concept heads connect these codes to a few masked exemplars, while an atom co-occurrence graph improves exemplar efficiency. Experiments on three public urban datasets and four VLMs demonstrate effective grounding and improved retrieval over zero-shot pooled embeddings. NYC case studies illustrate its utility for verifiable urban analysis. By separating archive encoding from concept acquisition, CityPedia provides a scalable basis for further analysis as questions evolve and footage accumulates.

\section*{Acknowledgments}
We thank Fan Zuo and Hongdao Meng for technical support, and Jing Zhang for discussion. This work was supported in part by NSF grants 2514030 and 2238968, by C2SMART, a Tier 1 University Transportation Center at New York University, and through the NYU IT High Performance Computing resources, services, and staff expertise. The contents of this paper reflect only the views of the authors, who are responsible for the facts, and do not represent the official views of any sponsoring agency.

\label{layout:main-text-end}
\clearpage
\global\CityPediaMainBodyfalse

{
    \small
    \bibliographystyle{ieeenat_fullname}
    \bibliography{references}
}

\clearpage
\suppressfloats[t]
\appendix
\section{Evaluation Protocol}\label{app:metrics}

This section gives the data splits and the full calculation of the metrics of Section~\ref{sec:setup}.

\paragraph{Datasets and splits.} The public releases of the three datasets hold no annotations for their official test sets. We therefore use the official validation set as our test set and split about 10\% of the official training images, by whole groups, into our validation split (Table~\ref{tab:public-data}). Each exemplar draw selects $B$ masked training images. The same exemplars serve every class, and the sets for $B=10$, 20 and 30 are nested.

\paragraph{Grounding.} We use pixel-wise annotation from the original dataset and the output space is per patch, so each labeled pixel takes the decision $\pi_p\ge\tau$ of the patch that contains its center, which gives $\hat{Y}_c(x)$. The pixel counts are summed over all test images, including those without the class, and the macro IoU averages $\mathrm{IoU}_c$ over the classes with positive pixels in the test set. Pixel recall, the share of annotated pixels inside $\hat{Y}_c(x)$ averaged over the same classes, ignores extra predicted area, such as pixels a patch adds beyond an object boundary. The row GT at patch resolution of Table~\ref{tab:public-main} keeps for each class the patch mask with the highest IoU given the ground truth, so its IoU is the highest that any decision on the $16\times16$ patch grid can reach. Its recall is the recall of that mask and is not a bound.

\paragraph{Single-class retrieval.} Retrieval is the mAP of $s(x)$ (Equation~\ref{eq:retrieval}) with one query per class. An image is positive when it has a labeled pixel of the class, and a query counts when it has at least one positive and one negative image. Average precision uses only the judged images of a query, and ties go by image identifier. The datasets were labeled for segmentation, and a class often appears in a large share of the test images, so we read a retrieval gain against the Random row, the mean prevalence of the queries, which is close to the average precision of a random ranking.

\begin{table}[t]
  \caption{\textbf{Preparation of public datasets.} The test set is the official validation split, and the training and validation splits divide the official training set by whole groups. Cityscapes and BDD100K are evaluated on the 19 Cityscapes training classes.}
  \label{tab:public-data}
  \centering
  \footnotesize
  \setlength{\tabcolsep}{3pt}
  \begin{tabular}{@{}l*{6}{r}@{}}
    \toprule
    & \multicolumn{2}{c}{TSP6K~\citep{jiang2024traffic}} & \multicolumn{2}{c}{Cityscapes~\citep{cordts2016cityscapes}} & \multicolumn{2}{c}{BDD100K~\citep{yu2020bdd100k}} \\
    \cmidrule(lr){2-3} \cmidrule(lr){4-5} \cmidrule(lr){6-7}
    & Images & Groups & Images & Groups & Images & Groups \\
    \midrule
    Training split & 2{,}699 & 2{,}699 & 2{,}677 & 1{,}587 & 6{,}151 & 5{,}479 \\
    Validation split & 300 & 300 & 298 & 298 & 849 & 621 \\
    Test set & 1{,}207 & 1{,}207 & 500 & 235 & 1{,}000 & 710 \\
    \midrule
    Evaluated classes & \multicolumn{2}{c}{21} & \multicolumn{2}{c}{19} & \multicolumn{2}{c}{19} \\
    Group unit & \multicolumn{2}{c}{image} & \multicolumn{2}{c}{city sequence} & \multicolumn{2}{c}{video} \\
    \bottomrule
  \end{tabular}
\end{table}

\begin{table}[t]
  \caption{\textbf{Composite queries.} Positive test images of each query ``$c_1$ next to $c_2$''. A dash marks a pair with fewer than 30 positive images in the validation split or the test set.}
  \label{tab:composite-queries}
  \centering
  \footnotesize
  \setlength{\tabcolsep}{1.5pt}
  \begin{tabular}{@{}lrrr@{}}
    \toprule
    Query & TSP6K~\citep{jiang2024traffic} & Cityscapes~\citep{cordts2016cityscapes} & BDD100K~\citep{yu2020bdd100k} \\
    \midrule
    Car next to sidewalk & 1{,}135 & 445 & 703 \\
    Person next to road & 886 & 385 & 353 \\
    Person next to car & 721 & 362 & 334 \\
    Bus next to person & 213 & -- & 37 \\
    Bicycle next to person & 355 & 261 & -- \\
    Truck next to road & 584 & 78 & 316 \\
    Vegetation next to sidewalk & 1{,}194 & 436 & 651 \\
    \midrule
    Test images & 1{,}207 & 500 & 1{,}000 \\
    \bottomrule
  \end{tabular}
\end{table}

\paragraph{Composite retrieval.} We augment composite queries by formulating a short phrase that involves at least two original labels. For a query ``$c_1$ next to $c_2$'', patch $p$ takes $\min\big(\pi^{c_1}_p,\max_{p'\in\mathcal{N}(p)}\pi^{c_2}_{p'}\big)$ as in Section~\ref{sec:method-composite}, where $\mathcal{N}(p)$ holds $p$ and its eight neighbors on the default 256-patch grid, and an image scores the mean of its $m$ largest values (Equation~\ref{eq:retrieval}). An image is positive when a pixel of $c_1$ lies in a patch whose neighborhood holds a pixel of $c_2$, and every other image with labeled pixels is negative. For the 1{,}024-patch grid, scoring and relevance labels use a $5\times5$ neighborhood, so the positive-image sets can differ between resolutions (Appendix~\ref{app:implementation}). Table~\ref{tab:composite-queries} lists the seven class pairs with their positive test images at the default resolution. A dataset scores a pair only when at least 30 images are positive in both its validation split and its test set, so TSP6K scores all seven, while Cityscapes and BDD100K each leave out a different pair. Composite mAP averages the average precision over the scored queries, and the Random row gives their mean prevalence.

\section{Additional Implementation Details}\label{app:implementation}
This section adds the detail that Section~\ref{sec:setup} (backbone ablation and training implementation), Section~\ref{sec:method-heads} (probing and graph adaptor) and Section~\ref{sec:discoveries} (New York City) leave out.

\begin{table}[t]
  \caption{\textbf{Backbone settings.} Each SAE reads the listed layer of its backbone, counted from zero, which gives 256 patch tokens of the listed dimension. The SAEs of CLIP and \mbox{PE-Core} also reconstruct the class token. \dag{}Image positions of a language block. \ddag{}Two by two patches are merged into one token.}
  \label{tab:backbone-config}
  \centering
  \footnotesize
  \setlength{\tabcolsep}{3pt}
  \begin{tabular}{@{}lccccc@{}}
    \toprule
    Backbone & Layer & Input (px) & Patch size & Dim & \# of tokens \\
    \midrule
    CLIP~\citep{radford2021learning} & 22 & 224 & 14 & 1{,}024 & 257 \\
    SigLIP~\citep{zhai2023sigmoid} & 25 & 224 & 14 & 1{,}152 & 256 \\
    PE-Core~\citep{bolya2026perception} & 22 & 224 & 14 & 1{,}024 & 257 \\
    Qwen3-VL-Emb~\citep{li2026qwen3} & 22\dag{} & 512 & 16\ddag{} & 2{,}048 & 256 \\
    \bottomrule
  \end{tabular}
\end{table}

\paragraph{Backbones and tokens.} The four backbones are CLIP ViT-L/14~\citep{radford2021learning} with 24 transformer blocks, SigLIP SO400M/14~\citep{zhai2023sigmoid} with 27, PE-Core L14~\citep{bolya2026perception} with 24, and Qwen3-VL-Embedding-2B~\citep{li2026qwen3} (dubbed Qwen3-VL-Emb), whose language model has 28 blocks. Table~\ref{tab:backbone-config} gives the layer, input size, patch size and token dimension of each backbone, where the layer is the index of the block that the SAE reads, counted from zero. The CLIP backbone is the OpenAI ViT-L/14 checkpoint with QuickGELU activations, its images are resized to $224\times224$ by bicubic squash resize without cropping, and its hook reads the residual-stream output of the listed block, before the final layer norm and the visual projection. Zero-shot retrieval runs PE-Core at its native 336 pixels and Qwen3-VL-Emb under its own resize rule.

\paragraph{SAE training.} Each token is $\ell_2$-normalized before the SAE, separately for the class token (if any) and the patch tokens. No head reads the code of the class token during inference. Training runs ten epochs without early stopping, in updates of 16 whole images as a batch, with Adam at a learning rate of $3\times10^{-4}$. Unless stated otherwise, results for SAE concept heads on the public datasets are averaged over three independent SAE training runs, each paired with three random exemplar draws, yielding nine combinations. Among the SAE families of Table~\ref{tab:arch-backbone}, BatchTopK~\citep{bussmann2024batchtopk} keeps the $kn$ largest pre-activations over a batch of $n$ tokens and at inference uses a threshold estimated during training. Matryoshka~\citep{bussmann2025learning} trains nested prefixes of the dictionary to reconstruct the input.

\paragraph{Head fitting and selection.} In the resized image, $v_p$ and $q_p$ are the shares of the area of patch $p$ that carry a label and that lie in the exemplar mask, with $0\le q_p\le v_p\le1$. Patches with $v_p>0$ enter the fit with the soft target $y_p=q_p/v_p$ and the weight $\omega_p=v_p/(B\sum_{p'}v_{p'})$, where $p'$ runs over the patches of the same image. With $f_p=\vw^{\top}\vz_p+b$ and sums over the fit patches of all images, the class-balanced loss of Equation~\ref{eq:graph} is
\begin{equation}
  \begin{aligned}
  \mathcal{L}_{\mathrm{cls}}(\vw,b)={}&\frac{\sum_p\omega_p\,y_p\log\left(1+e^{-f_p}\right)}{2\sum_p\omega_p\,y_p}\\
  &+\frac{\sum_p\omega_p\,(1-y_p)\log\left(1+e^{f_p}\right)}{2\sum_p\omega_p\,(1-y_p)}.
  \end{aligned}
  \label{eq:head-loss}
\end{equation}
The fit divides atom column $j$ by its weighted root mean square $r_j$ over the fit patches, minimizes in $\beta_j=r_jw_j$ and returns $w_j=\beta_j/r_j$, so the penalties of Equation~\ref{eq:graph} act on the scaled weights. The path takes the eight values $\lambda_t=\lambda_{\max}10^{-3t/7}$, $t=0,\dots,7$. Here $\lambda_{\max}$ is the largest absolute component of the data-loss gradient with respect to $\bm{\beta}$ at $\bm{\beta}=\mathbf{0}$ and $b=0$. The $\ell_2$ baseline uses three regularization candidates, compared with eight for the $\ell_1$ path. For each class and exemplar draw, the grounding head is the converged path point with the fewest atoms among those whose class IoU on the validation split is within 0.01 of the best, and the retrieval head follows the same rule with the class AP. A selected head with an empty entry is constant, so it gives every patch the probability $0.5$, marks every patch in grounding and ties every image in retrieval. It stays in the macro IoU and the mAP, as does the constant head of a class whose fit set has no positive or no negative patch, which happens with very few masked exemplars (Figure~\ref{fig:exemplar-sweep}).

\paragraph{Graph adaptor adjustment.} With graph adjacency $\mA$ and degree $g_i=\sum_j A_{ij}$, the normalized Laplacian has $L_{ii}=1$ and, for $i\ne j$, $L_{ij}=-A_{ij}/\sqrt{g_i g_j}$ on nodes of positive degree. Isolated nodes and atoms outside the graph carry no graph penalty. The graph adaptor adds $\lambda_g\,\bm{\beta}^{\top}\mL\bm{\beta}$, with $\lambda_g=\rho\,\lambda_{\max}$ and the same $\lambda_{\max}$ per class, to the same path. The nodes of the co-occurrence graph are the atoms active on at least 5 patches of the training split, counted without the class token. We retain each node's $\kappa=10$ strongest links before symmetrization and choose $\rho$ from $\{0.1,1,10\}$. One $\rho$ is selected per dataset, task and number of exemplars on the validation split, by the metric averaged over exemplar draws. The decoder graph of Table~\ref{tab:coselection} instead weights a pair of atoms by $\max(0,\cos(\vd_i,\vd_j))$ of their decoder columns.

\textbf{Higher-resolution queries.} All configurations in Table~\ref{tab:grid-main} use $B=30$ masked exemplars. The resolution-dependent query settings below also apply to Table~\ref{tab:grid-448}. The 256-patch setting uses top-4 aggregation and a $3\times3$ neighborhood for composite queries. The 1{,}024-patch setting instead uses top-16 aggregation and a $5\times5$ neighborhood.

\paragraph{Baseline scoring.}
The DN-CBM-style probe uses image-level labels from the same $B$ exemplars and composes class scores by their minimum. The PatchSAE argmax baseline uses heads without the graph adaptor and ranks each class by its patch share. Best atom and argmax combine binary patch maps with the neighborhood rule in Appendix~\ref{app:metrics} and rank images by the resulting region's patch share. The raw Patch-text cosine row in Table~\ref{tab:text-probing} is the MaskCLIP-style control: value-projected patch tokens score class-name text without an SAE or masks. Appendix~\ref{app:additional} gives its prompt and calibration settings.

\begin{figure}[t]
  \centering
  \includegraphics[width=\linewidth]{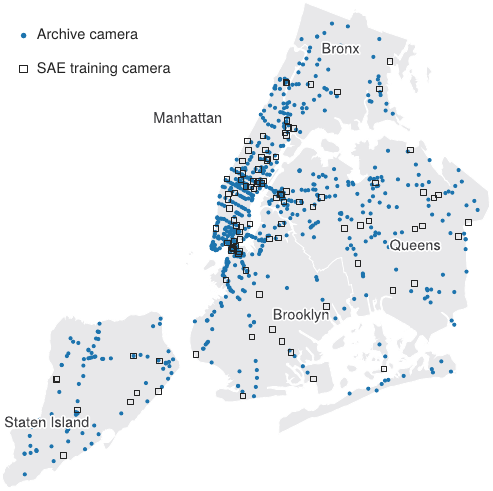}
  \caption{\textbf{Spatial distribution of NYC traffic cameras.} Blue dots are the 750 of the 946 archive cameras that have coordinates. Hollow squares are the 100 other cameras whose frames trained the SAE. Outlines come from NYC DCP.}
  \label{fig:nyc-cameras}
\end{figure}

\paragraph{NYC archive, benchmark and human review.} The frames of Section~\ref{sec:discoveries} come from the public feed of New York City Department of Transportation traffic cameras, each posting one JPEG every fifteen minutes. Figure~\ref{fig:nyc-cameras} maps the archive cameras that have coordinates and the 100 other cameras whose frames trained the SAE. Camera locations never enter the SAE. The SAE uses the CLIP hook and normalization above, and the heads are fit from pseudo-masks that SAM~3 produces from a fixed list of text queries. The in-house benchmark holds 3{,}258 frames from 200 four-hour sequences labeled by a VLM, with 2{,}626 test frames from 160 sequences, and Table~\ref{tab:nyc-retrieval} gives the macro AP on these machine pseudo-labels. Label accuracy was also checked manually. In the studies of Section~\ref{sec:discoveries} and Table~\ref{tab:nyc-studies}, human experts judged the returned frames with their source hidden, on lists fixed by rule before their cards were shown, and every question allowed the answer that the frames do not decide.

\section{Experiments Referenced in the Main Paper}\label{app:referenced}
This section provides more details about the experiments referred to in the main paper. We present experiments in groups of sections in the main paper for clarity.

\subsection{Graph-based adaptation (Section~\ref{sec:method-graph})}
\label{app:graph-adaptation}
\begin{table}[t]
  \caption{\textbf{Atoms of graph neighbors.} The share of atom pairs selected by one grounding head of CityPedia without the graph adaptor ($k=4$, $B$ masked exemplars) that are neighbors in each graph, against random sets of the same size among the atoms that the masked exemplars activate. We evaluate heads that select at least two graph nodes.}
  \label{tab:coselection}
  \centering
  \footnotesize
  \setlength{\tabcolsep}{4pt}
  \begin{tabular}{@{}llccc@{}}
    \toprule
    Graph & Atom set & TSP6K & Cityscapes & BDD100K \\
    \midrule
    \rowcolor{black!6}[0pt][\tabcolsep]\multicolumn{5}{@{}l}{\textbf{\boldmath $B=10$}} \\
    \multicolumn{2}{@{}l}{Heads} & 59.0 & 47.3 & 37.0 \\
    \addlinespace[1pt]
    \raisebox{-0.5\dimexpr2\normalbaselineskip\relax}[0pt][0pt]{Co-occurrence} & One head & 0.177 & 0.189 & 0.117 \\
     & Random sets & 0.010 & 0.009 & 0.007 \\
     & Ratio & 17.4$\times$ & 20.8$\times$ & 15.9$\times$ \\
    \cmidrule(l{0pt}r{0pt}){1-5}
    \raisebox{-0.5\dimexpr2\normalbaselineskip\relax}[0pt][0pt]{Decoder} & One head & 0.195 & 0.214 & 0.149 \\
     & Random sets & 0.014 & 0.015 & 0.012 \\
     & Ratio & 13.9$\times$ & 14.3$\times$ & 12.1$\times$ \\
    \midrule
    \rowcolor{black!6}[0pt][\tabcolsep]\multicolumn{5}{@{}l}{\textbf{\boldmath $B=30$}} \\
    \multicolumn{2}{@{}l}{Heads} & 60.7 & 51.0 & 45.7 \\
    \addlinespace[1pt]
    \raisebox{-0.5\dimexpr2\normalbaselineskip\relax}[0pt][0pt]{Co-occurrence} & One head & 0.208 & 0.271 & 0.153 \\
     & Random sets & 0.010 & 0.009 & 0.007 \\
     & Ratio & 21.2$\times$ & 31.2$\times$ & 22.7$\times$ \\
    \cmidrule(l{0pt}r{0pt}){1-5}
    \raisebox{-0.5\dimexpr2\normalbaselineskip\relax}[0pt][0pt]{Decoder} & One head & 0.232 & 0.305 & 0.194 \\
     & Random sets & 0.013 & 0.014 & 0.011 \\
     & Ratio & 17.9$\times$ & 22.3$\times$ & 17.5$\times$ \\
    \bottomrule
  \end{tabular}
\end{table}

Section~\ref{sec:method-graph} states that the atoms that a head selects are neighbors in the co-occurrence graph far more often than random atoms. Table~\ref{tab:coselection} counts this at $k=4$ for the grounding heads of CityPedia without the graph adaptor, selected on the validation split, in the co-occurrence graph and in the decoder graph of Section~\ref{app:implementation}. The main paper uses $k=32$ unless it states otherwise.
Averaged over three SAE training runs, \placeholder{12\% to 27\%} of the atom pairs that one head selects are neighbors in the co-occurrence graph and \placeholder{15\% to 30\%} in the decoder graph, over the three datasets and $B=10$ and 30. Random sets of the same size among the atoms that the masked exemplars activate reach \placeholder{0.7\% to 1.0\%} and \placeholder{1.1\% to 1.5\%}.
At the default $k=32$, the atom pairs of one grounding head are graph neighbors \placeholder{23 to 141} times as often as matched random sets, with shares of \placeholder{2.3\% to 14.3\%} against about \placeholder{0.1\%} (means over three SAE training runs, the three datasets, both graphs and $B=10$ and 30). Nearly all \placeholder{16{,}384} atoms are graph nodes at $k=32$, so random pairs are rarely neighbors and the ratio cannot be compared one to one with $k=4$.

\subsection{Grounding and retrieval (Section~\ref{sec:results-main})}
\label{app:grounding-retrieval}
\begin{table*}[t]
  \hypersetup{citecolor=black}
  \definecolor{cOursS1}{HTML}{D4EBFF}\definecolor{cOursS2}{HTML}{95C3E9}
  \renewcommand{\placeholder}[1]{#1}\caption{\textbf{Grounding and retrieval with 30 masked exemplars.} We evaluate CityPedia with $B=30$ on the test set with CLIP ViT-L/14 and $k=32$. The SD across SAE training runs is at most 0.021. Marks, italics and fills follow Table~\ref{tab:public-main}.}
  \label{tab:public-main-30}
  \centering
  \footnotesize
  \setlength{\tabcolsep}{4pt}
  \begin{tabular}{@{}l*{12}{>{\columncolor{white}[1.5pt][1.5pt]}c}}
    \toprule
     & \multicolumn{4}{c}{TSP6K} & \multicolumn{4}{c}{Cityscapes} & \multicolumn{4}{c}{BDD100K} \\
    \cmidrule(lr){2-5} \cmidrule(lr){6-9} \cmidrule(lr){10-13}
     & \multicolumn{2}{c}{Grounding} & \multicolumn{2}{c}{Retrieval} & \multicolumn{2}{c}{Grounding} & \multicolumn{2}{c}{Retrieval} & \multicolumn{2}{c}{Grounding} & \multicolumn{2}{c}{Retrieval} \\
    \cmidrule(lr){2-3} \cmidrule(lr){4-5} \cmidrule(lr){6-7} \cmidrule(lr){8-9} \cmidrule(lr){10-11} \cmidrule(lr){12-13}
    Method & IoU & Recall & Single & Composite & IoU & Recall & Single & Composite & IoU & Recall & Single & Composite \\
    \midrule
    GT at patch resolution\S{} & \placeholder{0.478} & \placeholder{0.679} & -- & -- & \placeholder{0.599} & \placeholder{0.761} & -- & -- & \placeholder{0.641} & \placeholder{0.777} & -- & -- \\
    \midrule
    Random & -- & -- & 0.821 & \placeholder{0.602} & -- & -- & 0.632 & \placeholder{0.656} & -- & -- & 0.500 & \placeholder{0.399} \\
    Zero-shot~\cite{radford2021learning} & -- & -- & \textit{0.849} & \textit{\placeholder{0.615}} & -- & -- & \textit{0.716} & \textit{\placeholder{0.691}} & -- & -- & \cellcolor{cOursS1}\textit{0.561} & \cellcolor{cOursS1}\textit{\placeholder{0.488}} \\
    \midrule
    DN-CBM-style\dag{}~\cite{rao2024discover} & -- & -- & \placeholder{0.842} & \placeholder{0.631} & -- & -- & \placeholder{0.666} & \placeholder{0.685} & -- & -- & \placeholder{0.537} & \placeholder{0.466} \\
    PatchSAE~\citep{lim2025sparse}, best atom & \cellcolor{cOursS1}\placeholder{0.119} & \cellcolor{cOursS1}\placeholder{0.160} & \placeholder{0.810} & \cellcolor{cOursS1}\placeholder{0.639} & \placeholder{0.118} & \placeholder{0.153} & \cellcolor{cOursS1}\placeholder{0.722} & \cellcolor{cOursS1}\placeholder{0.709} & \placeholder{0.092} & \placeholder{0.108} & \cellcolor{cOursS1}\placeholder{0.561} & \placeholder{0.445} \\
    PatchSAE~\citep{lim2025sparse}, argmax\ddag{} & \placeholder{0.112} & \placeholder{0.147} & \cellcolor{cOursS1}\placeholder{0.854} & \placeholder{0.632} & \cellcolor{cOursS1}\placeholder{0.164} & \cellcolor{cOursS1}\placeholder{0.206} & \placeholder{0.676} & \placeholder{0.692} & \cellcolor{cOursS1}\placeholder{0.155} & \cellcolor{cOursS1}\placeholder{0.203} & \placeholder{0.521} & \placeholder{0.404} \\
    \cmidrule{1-13}
    \textbf{CityPedia} (ours) & \cellcolor{cOursS2!85}\placeholder{0.264} & \cellcolor{cOursS2!85}\placeholder{0.455} & \cellcolor{cOursS2!85}\placeholder{0.923} & \cellcolor{cOursS2!85}\placeholder{0.748} & \cellcolor{cOursS2!85}\placeholder{0.298} & \cellcolor{cOursS2!85}\placeholder{0.527} & \cellcolor{cOursS2!85}\placeholder{0.775} & \cellcolor{cOursS2!85}\placeholder{0.798} & \cellcolor{cOursS2!85}\placeholder{0.249} & \cellcolor{cOursS2!85}\placeholder{0.495} & \cellcolor{cOursS2!85}\placeholder{0.627} & \cellcolor{cOursS2!85}\placeholder{0.620} \\
    \bottomrule
  \end{tabular}
\end{table*}

In single-class retrieval with $B=30$, CityPedia ranks above zero-shot retrieval on every dataset by 0.074, 0.059 and 0.066 mAP (Table~\ref{tab:public-main-30}). Table~\ref{tab:public-main-30} gives the full results at this budget.
The DN-CBM-style probe~\citep{rao2024discover} again stays below zero-shot retrieval on single-class queries. With $B=30$, CityPedia reaches a macro IoU of \placeholder{0.264, 0.298 and 0.249} while the two PatchSAE~\citep{lim2025sparse} baselines, best atom and argmax, stay at or below \placeholder{0.164}, and its pixel recall of \placeholder{0.455, 0.527 and 0.495} is more than twice theirs. In composite retrieval CityPedia reaches \placeholder{0.748, 0.798 and 0.620} mAP, against \placeholder{0.615, 0.691 and 0.488} for zero-shot retrieval. The patch-resolution bound of the first row does not depend on $B$ and caps macro IoU at \placeholder{0.478, 0.599 and 0.641}.

\textbf{Qualitative public-benchmark examples.} Figures~\ref{fig:public-grounding}, \ref{fig:composite-examples}, and~\ref{fig:public-atoms} show individual fits from one SAE training run and one exemplar draw, rather than predictions averaged over training runs. The grounding panels are selected best cases for CityPedia. For the composite examples, one query per dataset is selected by the largest first-error rank advantage for CityPedia. Across the 10 queries with fitted constituent heads, its first error is later than that of zero-shot retrieval on 8 and earlier on 2.

\subsection{SAE families across VLM backbones (Section~\ref{sec:results-ablation})}
\label{app:sae-families}

\begin{table*}[t]
  \caption{\textbf{SAE families on four backbones.} TopK, BatchTopK and Matryoshka SAEs ($k=4$) on the test set with 30 masked exemplars, each trained on the tokens of its backbone in Table~\ref{tab:backbone-config} and read by CityPedia with and without the graph adaptor. Zero-shot retrieval uses the output embedding of each backbone and is in italics. The reconstruction band gives the FVU and the MSE per element of each SAE on the unit-length patch tokens of the test set, with the calibrated threshold for BatchTopK and Matryoshka. MSE compares families within a backbone, and FVU also across backbones.}
  \label{tab:arch-backbone}
  \centering
  \footnotesize
  \setlength{\tabcolsep}{4pt}
  \begin{tabular}{@{}ll*{12}{c}@{}}
    \toprule
    & & \multicolumn{4}{c}{TSP6K} & \multicolumn{4}{c}{Cityscapes} & \multicolumn{4}{c}{BDD100K} \\
    \cmidrule(lr){3-6} \cmidrule(lr){7-10} \cmidrule(lr){11-14}
    & & \multicolumn{2}{c}{Grounding} & \multicolumn{2}{c}{Retrieval} & \multicolumn{2}{c}{Grounding} & \multicolumn{2}{c}{Retrieval} & \multicolumn{2}{c}{Grounding} & \multicolumn{2}{c}{Retrieval} \\
    \cmidrule(lr){3-4} \cmidrule(lr){5-6} \cmidrule(lr){7-8} \cmidrule(lr){9-10} \cmidrule(lr){11-12} \cmidrule(lr){13-14}
    Backbone & SAE & IoU & Recall & Single & Composite & IoU & Recall & Single & Composite & IoU & Recall & Single & Composite \\
    \midrule
    \rowcolor{black!6}[0pt][\tabcolsep]\multicolumn{14}{@{}l}{\textbf{CityPedia}} \\
    \raisebox{-0.5\dimexpr2\normalbaselineskip\relax}[0pt][0pt]{CLIP} & TopK & 0.253 & 0.476 & 0.921 & 0.741 & 0.285 & 0.514 & 0.772 & 0.789 & 0.240 & 0.501 & 0.631 & 0.614 \\
     & BatchTopK & 0.247 & 0.511 & 0.918 & 0.733 & 0.280 & 0.532 & 0.776 & 0.792 & 0.236 & 0.503 & 0.633 & 0.615 \\
     & Matryoshka & 0.240 & 0.522 & 0.917 & 0.738 & 0.274 & 0.527 & 0.768 & 0.785 & 0.233 & 0.533 & 0.634 & 0.613 \\
    \cmidrule(l{0pt}r{0pt}){1-14}
    \raisebox{-0.5\dimexpr2\normalbaselineskip\relax}[0pt][0pt]{SigLIP} & TopK & 0.212 & 0.459 & 0.914 & 0.728 & 0.260 & 0.507 & 0.784 & 0.790 & 0.205 & 0.478 & 0.612 & 0.596 \\
     & BatchTopK & 0.205 & 0.464 & 0.916 & 0.725 & 0.253 & 0.526 & 0.773 & 0.784 & 0.208 & 0.503 & 0.618 & 0.597 \\
     & Matryoshka & 0.201 & 0.492 & 0.917 & 0.734 & 0.245 & 0.551 & 0.778 & 0.795 & 0.204 & 0.515 & 0.619 & 0.600 \\
    \cmidrule(l{0pt}r{0pt}){1-14}
    \raisebox{-0.5\dimexpr2\normalbaselineskip\relax}[0pt][0pt]{PE-Core} & TopK & 0.230 & 0.473 & 0.921 & 0.739 & 0.260 & 0.504 & 0.788 & 0.792 & 0.213 & 0.495 & 0.632 & 0.621 \\
     & BatchTopK & 0.225 & 0.496 & 0.922 & 0.750 & 0.261 & 0.529 & 0.800 & 0.793 & 0.208 & 0.504 & 0.635 & 0.633 \\
     & Matryoshka & 0.222 & 0.498 & 0.924 & 0.743 & 0.254 & 0.536 & 0.801 & 0.800 & 0.205 & 0.517 & 0.631 & 0.634 \\
    \cmidrule(l{0pt}r{0pt}){1-14}
    \raisebox{-0.5\dimexpr2\normalbaselineskip\relax}[0pt][0pt]{Qwen3-VL-Emb} & TopK & 0.191 & 0.428 & 0.924 & 0.755 & 0.204 & 0.464 & 0.812 & 0.795 & 0.167 & 0.418 & 0.671 & 0.650 \\
     & BatchTopK & 0.176 & 0.463 & 0.920 & 0.761 & 0.190 & 0.490 & 0.815 & 0.792 & 0.162 & 0.449 & 0.673 & 0.646 \\
     & Matryoshka & 0.165 & 0.460 & 0.916 & 0.760 & 0.180 & 0.515 & 0.810 & 0.796 & 0.157 & 0.472 & 0.669 & 0.630 \\
    \midrule
    \rowcolor{black!6}[0pt][\tabcolsep]\multicolumn{14}{@{}l}{\textbf{CityPedia without the graph adaptor}} \\
    \raisebox{-0.5\dimexpr2\normalbaselineskip\relax}[0pt][0pt]{CLIP} & TopK & 0.238 & 0.489 & 0.911 & 0.735 & 0.268 & 0.500 & 0.771 & 0.779 & 0.213 & 0.466 & 0.619 & 0.576 \\
     & BatchTopK & 0.237 & 0.523 & 0.914 & 0.728 & 0.266 & 0.533 & 0.770 & 0.780 & 0.215 & 0.511 & 0.623 & 0.599 \\
     & Matryoshka & 0.228 & 0.545 & 0.916 & 0.736 & 0.263 & 0.545 & 0.764 & 0.783 & 0.221 & 0.530 & 0.627 & 0.585 \\
    \cmidrule(l{0pt}r{0pt}){1-14}
    \raisebox{-0.5\dimexpr2\normalbaselineskip\relax}[0pt][0pt]{SigLIP} & TopK & 0.200 & 0.457 & 0.911 & 0.721 & 0.245 & 0.497 & 0.778 & 0.786 & 0.190 & 0.468 & 0.603 & 0.579 \\
     & BatchTopK & 0.200 & 0.468 & 0.913 & 0.720 & 0.242 & 0.536 & 0.768 & 0.780 & 0.202 & 0.513 & 0.611 & 0.581 \\
     & Matryoshka & 0.198 & 0.506 & 0.916 & 0.731 & 0.237 & 0.574 & 0.774 & 0.793 & 0.201 & 0.539 & 0.619 & 0.598 \\
    \cmidrule(l{0pt}r{0pt}){1-14}
    \raisebox{-0.5\dimexpr2\normalbaselineskip\relax}[0pt][0pt]{PE-Core} & TopK & 0.216 & 0.464 & 0.918 & 0.734 & 0.246 & 0.482 & 0.787 & 0.782 & 0.191 & 0.446 & 0.619 & 0.600 \\
     & BatchTopK & 0.213 & 0.502 & 0.920 & 0.748 & 0.253 & 0.521 & 0.796 & 0.779 & 0.194 & 0.485 & 0.628 & 0.618 \\
     & Matryoshka & 0.211 & 0.520 & 0.921 & 0.740 & 0.246 & 0.548 & 0.796 & 0.794 & 0.199 & 0.512 & 0.632 & 0.630 \\
    \cmidrule(l{0pt}r{0pt}){1-14}
    \raisebox{-0.5\dimexpr2\normalbaselineskip\relax}[0pt][0pt]{Qwen3-VL-Emb} & TopK & 0.186 & 0.425 & 0.921 & 0.750 & 0.199 & 0.460 & 0.796 & 0.797 & 0.163 & 0.422 & 0.655 & 0.630 \\
     & BatchTopK & 0.174 & 0.465 & 0.917 & 0.753 & 0.189 & 0.500 & 0.806 & 0.792 & 0.159 & 0.460 & 0.654 & 0.616 \\
     & Matryoshka & 0.161 & 0.516 & 0.915 & 0.755 & 0.178 & 0.527 & 0.806 & 0.796 & 0.157 & 0.481 & 0.664 & 0.609 \\
    \midrule
    \rowcolor{black!6}[0pt][\tabcolsep]\multicolumn{14}{@{}l}{\textbf{SAE reconstruction on the test set}} \\
    & & \multicolumn{2}{c}{FVU} & \multicolumn{2}{c}{MSE ($\times 10^{-4}$)} & \multicolumn{2}{c}{FVU} & \multicolumn{2}{c}{MSE ($\times 10^{-4}$)} & \multicolumn{2}{c}{FVU} & \multicolumn{2}{c}{MSE ($\times 10^{-4}$)} \\
    \cmidrule(l{0pt}r{0pt}){3-14}
    \raisebox{-0.5\dimexpr2\normalbaselineskip\relax}[0pt][0pt]{CLIP} & TopK & \multicolumn{2}{c}{0.394} & \multicolumn{2}{c}{3.099} & \multicolumn{2}{c}{0.409} & \multicolumn{2}{c}{3.212} & \multicolumn{2}{c}{0.425} & \multicolumn{2}{c}{3.421} \\
     & BatchTopK & \multicolumn{2}{c}{0.410} & \multicolumn{2}{c}{3.227} & \multicolumn{2}{c}{0.427} & \multicolumn{2}{c}{3.356} & \multicolumn{2}{c}{0.440} & \multicolumn{2}{c}{3.535} \\
     & Matryoshka & \multicolumn{2}{c}{0.419} & \multicolumn{2}{c}{3.294} & \multicolumn{2}{c}{0.436} & \multicolumn{2}{c}{3.422} & \multicolumn{2}{c}{0.450} & \multicolumn{2}{c}{3.621} \\
    \cmidrule(l{0pt}r{0pt}){1-14}
    \raisebox{-0.5\dimexpr2\normalbaselineskip\relax}[0pt][0pt]{SigLIP} & TopK & \multicolumn{2}{c}{0.348} & \multicolumn{2}{c}{2.334} & \multicolumn{2}{c}{0.357} & \multicolumn{2}{c}{2.330} & \multicolumn{2}{c}{0.355} & \multicolumn{2}{c}{2.489} \\
     & BatchTopK & \multicolumn{2}{c}{0.366} & \multicolumn{2}{c}{2.456} & \multicolumn{2}{c}{0.380} & \multicolumn{2}{c}{2.476} & \multicolumn{2}{c}{0.379} & \multicolumn{2}{c}{2.661} \\
     & Matryoshka & \multicolumn{2}{c}{0.375} & \multicolumn{2}{c}{2.518} & \multicolumn{2}{c}{0.389} & \multicolumn{2}{c}{2.539} & \multicolumn{2}{c}{0.392} & \multicolumn{2}{c}{2.748} \\
    \cmidrule(l{0pt}r{0pt}){1-14}
    \raisebox{-0.5\dimexpr2\normalbaselineskip\relax}[0pt][0pt]{PE-Core} & TopK & \multicolumn{2}{c}{0.344} & \multicolumn{2}{c}{2.395} & \multicolumn{2}{c}{0.362} & \multicolumn{2}{c}{2.566} & \multicolumn{2}{c}{0.369} & \multicolumn{2}{c}{2.685} \\
     & BatchTopK & \multicolumn{2}{c}{0.361} & \multicolumn{2}{c}{2.511} & \multicolumn{2}{c}{0.382} & \multicolumn{2}{c}{2.708} & \multicolumn{2}{c}{0.389} & \multicolumn{2}{c}{2.833} \\
     & Matryoshka & \multicolumn{2}{c}{0.373} & \multicolumn{2}{c}{2.600} & \multicolumn{2}{c}{0.393} & \multicolumn{2}{c}{2.786} & \multicolumn{2}{c}{0.406} & \multicolumn{2}{c}{2.956} \\
    \cmidrule(l{0pt}r{0pt}){1-14}
    \raisebox{-0.5\dimexpr2\normalbaselineskip\relax}[0pt][0pt]{Qwen3-VL-Emb} & TopK & \multicolumn{2}{c}{0.246} & \multicolumn{2}{c}{0.575} & \multicolumn{2}{c}{0.250} & \multicolumn{2}{c}{0.592} & \multicolumn{2}{c}{0.265} & \multicolumn{2}{c}{0.628} \\
     & BatchTopK & \multicolumn{2}{c}{0.268} & \multicolumn{2}{c}{0.624} & \multicolumn{2}{c}{0.271} & \multicolumn{2}{c}{0.641} & \multicolumn{2}{c}{0.289} & \multicolumn{2}{c}{0.685} \\
     & Matryoshka & \multicolumn{2}{c}{0.284} & \multicolumn{2}{c}{0.662} & \multicolumn{2}{c}{0.289} & \multicolumn{2}{c}{0.684} & \multicolumn{2}{c}{0.309} & \multicolumn{2}{c}{0.733} \\
    \midrule
    \rowcolor{black!6}[0pt][\tabcolsep]\multicolumn{14}{@{}l}{\textbf{Zero-shot retrieval with the output embedding of each backbone, no SAE}} \\
    CLIP &  & -- & -- & \textit{0.849} & \textit{0.615} & -- & -- & \textit{0.716} & \textit{0.691} & -- & -- & \textit{0.561} & \textit{0.488} \\
    SigLIP &  & -- & -- & \textit{0.846} & \textit{0.641} & -- & -- & \textit{0.701} & \textit{0.710} & -- & -- & \textit{0.582} & \textit{0.531} \\
    PE-Core &  & -- & -- & \textit{0.878} & \textit{0.635} & -- & -- & \textit{0.769} & \textit{0.706} & -- & -- & \textit{0.631} & \textit{0.516} \\
    Qwen3-VL-Emb &  & -- & -- & \textit{0.870} & \textit{0.668} & -- & -- & \textit{0.784} & \textit{0.734} & -- & -- & \textit{0.611} & \textit{0.486} \\
    \bottomrule
  \end{tabular}
\end{table*}

\begin{table*}[t]
  \caption{\textbf{SAE families at \boldsymbol{$k=32$} on CLIP.} FVU and MSE (in units of $10^{-4}$) are measured as in Table~\ref{tab:arch-backbone}, and the other columns, with Comp.\ for Composite, are evaluated by CityPedia with 30 masked exemplars.}
  \label{tab:arch-k32}
  \centering
  \footnotesize
  \setlength{\tabcolsep}{3pt}
  \begin{tabular}{@{}l*{18}{c}@{}}
    \toprule
    & \multicolumn{6}{c}{TSP6K} & \multicolumn{6}{c}{Cityscapes} & \multicolumn{6}{c}{BDD100K} \\
    \cmidrule(lr){2-7} \cmidrule(lr){8-13} \cmidrule(lr){14-19}
    & \multicolumn{2}{c}{SAE} & \multicolumn{2}{c}{Grounding} & \multicolumn{2}{c}{Retrieval} & \multicolumn{2}{c}{SAE} & \multicolumn{2}{c}{Grounding} & \multicolumn{2}{c}{Retrieval} & \multicolumn{2}{c}{SAE} & \multicolumn{2}{c}{Grounding} & \multicolumn{2}{c}{Retrieval} \\
    \cmidrule(lr){2-3} \cmidrule(lr){4-5} \cmidrule(lr){6-7} \cmidrule(lr){8-9} \cmidrule(lr){10-11} \cmidrule(lr){12-13} \cmidrule(lr){14-15} \cmidrule(lr){16-17} \cmidrule(lr){18-19}
    SAE & FVU & MSE & IoU & Recall & Single & Comp. & FVU & MSE & IoU & Recall & Single & Comp. & FVU & MSE & IoU & Recall & Single & Comp. \\
    \midrule
    TopK & 0.245 & 1.926 & 0.264 & 0.455 & 0.923 & 0.748 & 0.252 & 1.979 & 0.298 & 0.527 & 0.775 & 0.798 & 0.254 & 2.038 & 0.249 & 0.495 & 0.627 & 0.620 \\
    BatchTopK & 0.242 & 1.900 & 0.262 & 0.463 & 0.923 & 0.745 & 0.254 & 1.992 & 0.298 & 0.519 & 0.780 & 0.801 & 0.255 & 2.049 & 0.248 & 0.501 & 0.628 & 0.622 \\
    Matryoshka & 0.244 & 1.918 & 0.264 & 0.497 & 0.921 & 0.742 & 0.257 & 2.020 & 0.293 & 0.541 & 0.770 & 0.800 & 0.260 & 2.090 & 0.248 & 0.528 & 0.626 & 0.620 \\
    \bottomrule
  \end{tabular}
\end{table*}

\paragraph{SAE families on four backbones.}
Table~\ref{tab:arch-backbone} compares TopK~\citep{gao2025scaling}, BatchTopK~\citep{bussmann2024batchtopk} and Matryoshka~\citep{bussmann2025learning} SAEs at $k=4$ across four backbones on the test set as means over three SAE training runs in four metrics, for CityPedia with and without the graph adaptor.
A family differs from TopK in a metric when the means differ by more than 0.01 in macro IoU or pixel recall, or 0.02 in mAP, in the same direction on at least two datasets.
For the head without the graph adaptor, no family differs from TopK on CLIP, SigLIP and PE-Core in macro IoU or mAP, while on Qwen3-VL-Emb both families have a lower macro IoU than TopK on all three datasets.
With the graph adaptor, both families differ from TopK in macro IoU on Qwen3-VL-Emb, and Matryoshka also on CLIP and SigLIP, by 0.013 and 0.011 and by 0.011 and 0.015 on TSP6K and Cityscapes, while no mAP difference passes the margin. With this head, the mean macro IoU of Matryoshka is below that of TopK at all 12 backbone and dataset points.
Both families have a higher pixel recall than TopK at every point under both heads, by 0.002 to 0.054 with the graph adaptor and 0.011 to 0.091 without it, and differ from TopK in pixel recall on every backbone.

Table~\ref{tab:arch-backbone} also gives the reconstruction error of each family on the patch tokens of the test set, as the fraction of variance unexplained (FVU) and the mean squared error (MSE). TopK has the lowest FVU at all \placeholder{12} backbone and dataset points, and BatchTopK and Matryoshka are \placeholder{0.014 to 0.044} higher. For CityPedia with the graph adaptor and $B=30$, lower reconstruction error did not give better retrieval, because no family leads consistently in single-class or composite mAP and TopK stays within 0.02 of the best family. Lower reconstruction error also came with lower pixel recall, where TopK is \placeholder{0.018 to 0.054} below the best family. Differences in macro IoU were small and followed reconstruction, with the order of the FVU at \placeholder{10} of the 12 points. MSE compares families within one backbone only, because the token dimension differs between backbones.
With $k=32$ on CLIP (Table~\ref{tab:arch-k32}), the FVU of the three families differs by less than \placeholder{0.01} on every dataset, where TopK is lowest on Cityscapes and BDD100K and BatchTopK is lowest on TSP6K, on which its calibrated threshold keeps on average about \placeholder{10\%} more than 32 codes per patch.
In the other columns of Table~\ref{tab:arch-k32}, the three families stay within \placeholder{0.01} of each other in macro IoU and in single-class and composite mAP on every dataset. The order in FVU does not match the order in pixel recall, which is highest for Matryoshka on all three datasets, \placeholder{0.01 to 0.04} above TopK, although its FVU is the highest on Cityscapes and BDD100K.

\subsection{Application on NYC traffic cameras (Section~\ref{sec:discoveries})}
\label{app:nyc-studies}
\begin{table*}[t]
  \caption{\textbf{NYC query studies.} All studies use the February and March 2023 archive and the SAE of Section~\ref{sec:discoveries} ($k=32$), and human experts judged every frame except the ranked hits behind the weekend rates. The upper blocks expand the two studies of Section~\ref{sec:discoveries}, and the lower blocks are additional experiments. Role is what a list does in its study.}
  \label{tab:nyc-studies}
  \centering
  \footnotesize
  \setlength{\tabcolsep}{4pt}
  \begin{tabular*}{\textwidth}{@{\extracolsep{\fill}}lll@{\hspace{12pt}}lll@{}}
    \toprule
    \multicolumn{3}{@{}c}{Query} & \multicolumn{3}{c@{}}{Reading} \\
    \cmidrule(r){1-3} \cmidrule(l){4-6}
    Concept & List & Role & Judged unit & Result & 95\% interval \\
    \midrule
    \multicolumn{6}{@{}l}{\emph{Additional checks for Section~\ref{sec:discoveries}}} \\
    \rowcolor{black!6}[0pt][\tabcolsep]\multicolumn{6}{@{}l}{\textbf{MTA bus by camera.} 421 surface-street cameras, 54 dates, one random day frame judged per camera} \\
    \raisebox{-0.5\dimexpr2\normalbaselineskip\relax}[0pt][0pt]{MTA bus} & Top third & query & cameras with an MTA bus & \placeholder{37} of 140 &  \\
     & Bottom third & control & cameras with an MTA bus & \placeholder{4} of 140 &  \\
     & Top minus bottom & difference & percentage points & \placeholder{+23.6} & \placeholder{15.7 to 31.6} \\
    \addlinespace[2pt]
    \rowcolor{black!6}[0pt][\tabcolsep]\multicolumn{6}{@{}l}{\textbf{School bus at weekends.} Top 300 hits per query, 678 cameras, 1{,}581{,}422 frames} \\
    \raisebox{-0.5\dimexpr\normalbaselineskip\relax}[0pt][0pt]{School bus} & Weekend rate & query & weekend over school-day rate & \placeholder{0.05} & \placeholder{0.00 to 0.08} \\
     & Judged hits & check & hits showing it & \placeholder{30} of 30 &  \\
    \raisebox{-0.5\dimexpr\normalbaselineskip\relax}[0pt][0pt]{MTA bus} & Weekend rate & control & weekend over school-day rate & \placeholder{0.97} & \placeholder{0.74 to 1.27} \\
     & Judged hits & check & hits showing it & \placeholder{30} of 30 &  \\
    \midrule
    \multicolumn{6}{@{}l}{\emph{Additional experiments}} \\
    \rowcolor{black!6}[0pt][\tabcolsep]\multicolumn{6}{@{}l}{\textbf{Work zone.} 691 archive cameras, no control list} \\
    \raisebox{-0.5\dimexpr\normalbaselineskip\relax}[0pt][0pt]{Work zone} & Example cells & input & cells showing it & \placeholder{5} of \placeholder{5}, \placeholder{4} cameras &  \\
     & Top 20 frames & query & frames showing it & \placeholder{20} of 20, \placeholder{13} cameras &  \\
    \addlinespace[2pt]
    \rowcolor{black!6}[0pt][\tabcolsep]\multicolumn{6}{@{}l}{\textbf{Sparse code against dense tokens.} Top 20 frames per query from each code, 37 cameras, 68{,}865 frames} \\
    FedEx truck & Sparse and dense & paired & frames showing it & \placeholder{20} and \placeholder{20} &  \\
    MTA bus & Sparse and dense & paired & frames showing it & \placeholder{20} and \placeholder{20} &  \\
    School bus & Sparse and dense & paired & frames showing it & \placeholder{20} and \placeholder{20} &  \\
    Truck & Sparse and dense & paired & frames showing it & \placeholder{19} and \placeholder{20} &  \\
    Garbage truck & Sparse and dense & paired & frames showing it & \placeholder{6} and \placeholder{5} &  \\
    \addlinespace[2pt]
    \rowcolor{black!6}[0pt][\tabcolsep]\multicolumn{6}{@{}l}{\textbf{Street parking.} Top 10 frames per list, 10 cameras, 428 judged cards} \\
    \raisebox{-0.5\dimexpr3\normalbaselineskip\relax}[0pt][0pt]{Street parking} & Composite score & query & frames showing it & \placeholder{6} of 10 &  \\
     & Whole-frame sparse code & control & frames showing it & \placeholder{1} of 10 &  \\
     & Whole-frame CLIP & control & frames showing it & \placeholder{8} of 10 &  \\
     & Ranking comparison & rule & cameras with a pair & \placeholder{7}, rule needs 8 &  \\
    \bottomrule
  \end{tabular*}
\end{table*}

\paragraph{Public transit over place and time.}
Manual inspection of one randomly selected day frame per camera identified an MTA bus at \placeholder{37} of 140 top-third cameras and at \placeholder{4} of 140 bottom-third ones. The thirds come from a ranking of the 421 surface-street cameras by their MTA bus share, fixed before any frame was judged, and Table~\ref{tab:nyc-studies} adds the difference between them, whose 95\% Newcombe interval lies above zero.
All studies follow the review protocol mentioned in Section~\ref{app:implementation}, and the cards of the MTA bus, bus-lane and work-zone lists also hid the score and rank of each frame.
The weekend block counts hits among the 300 top frames of each query. At weekends school buses reach \placeholder{0.05} of their school-day rate, while MTA buses remain at a similar level of \placeholder{0.97}, and all \placeholder{30} judged hits of each query show the vehicle.

\paragraph{A car in a bus lane.}
Section~\ref{sec:discoveries} reports that \placeholder{28} of the top 100 frames of this query show a vehicle other than a bus in a bus lane, against \placeholder{2} of 100 for zero-shot retrieval with CLIP. The query reads the car head of CityPedia without the graph adaptor inside a lane region that is learned post hoc from hand-marked frames and accumulated over each camera view. Both lists rank the same \placeholder{1{,}288{,}656} day frames from \placeholder{678} cameras, each top 100 takes at most \placeholder{4} frames per camera, and the CLIP list uses the cosine of the whole-frame embedding with ``a car driving in a bus lane''. A frame counts when a vehicle other than a bus is in a lane painted red, and the experts did not see which list a frame came from.
As in Section~\ref{sec:discoveries}, these frames are not counts of violations, because a frame cannot show whether a vehicle is turning or allowed in the lane. However, one can apply the NYC regulation with time information to screen the detected events, which is part of post-analysis.

\begin{figure*}[t]
  \centering
  \includegraphics[width=\linewidth]{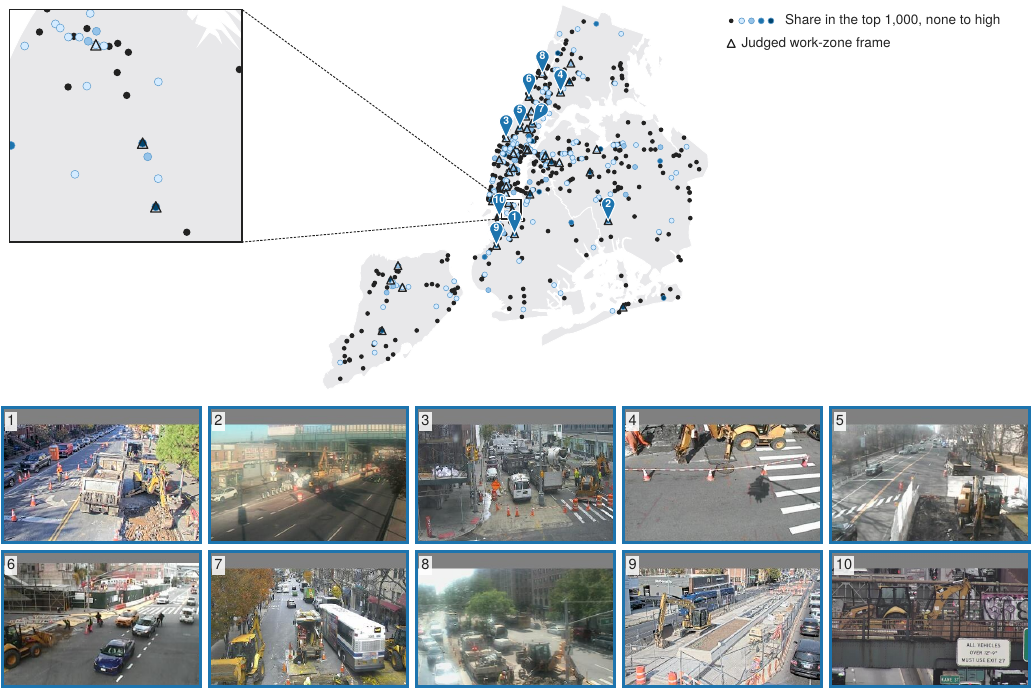}
  \caption{\textbf{The work-zone query over 16 months.} Each dot is one of the 662 searched cameras, colored by the share of its searched frames among the query's top 1{,}000, and black for none. Triangles mark the query's top 40 frames, one per camera, the only frames that were judged, all as work zones. Pins mark the ten highest ranked of them, shown below in rank order, and the view at left enlarges the area with the most judged frames.}
  \label{fig:nyc-workzone-map}
\end{figure*}
 \paragraph{Work-zone query over 16 months.}
The work-zone block of Table~\ref{tab:nyc-studies} is a separate check on the February and March archive. The work-zone query of Section~\ref{sec:discoveries} returns work zones in \placeholder{40} of its top \placeholder{40} frames. Work zones are rare, so this query searches \placeholder{16} further months of the same camera feed, outside February and March 2023 and encoded with the same SAE (TopK) and VLM backbone (CLIP). The other studies stay on the archive, because the number of frames that human experts can judge is limited. The query is the mean code of the five example regions, and each frame keeps only the \placeholder{32} atoms that rise most above the usual level of its camera. The searched frames are a one-in-eight sample of the frames from 08:15 to 15:30 in these months, \placeholder{997{,}059} frames on \placeholder{662} cameras not used to develop the query. The list keeps the best frame of each camera, and the experts did not see the camera or date of a frame. We defined this list after seeing earlier lists on these months.
Figure~\ref{fig:nyc-workzone-map} places the 40 judged frames of this list, one per camera, among the \placeholder{662} searched cameras and shows the ten highest ranked of them. It also colors each searched camera by the share of its searched frames that are among the \placeholder{1{,}000} frames the query ranks highest, and \placeholder{221} of the \placeholder{662} cameras hold at least one of them. Only the 40 frames shown as triangles were judged. They are the best frame of each of the first 40 cameras and lie at ranks 1 to \placeholder{158}, so this map is descriptive and says nothing about how many of the other top frames show a work zone.

\AddToHook{cmd/@makecol/before}[citypedia-supp-bottom]{\ifnum\value{page}=\getpagerefnumber{layout:supp-text-end}\relax
    \raggedbottom
  \else
    \flushbottom
  \fi
}
\section{Additional Experiments}\label{app:additional}
We conduct additional experiments that we believe are helpful to understand why and how the SAE works in our case.

\subsection{Sparsity of the codes}

\begin{figure*}[t]
  \centering
  \includegraphics[width=\linewidth]{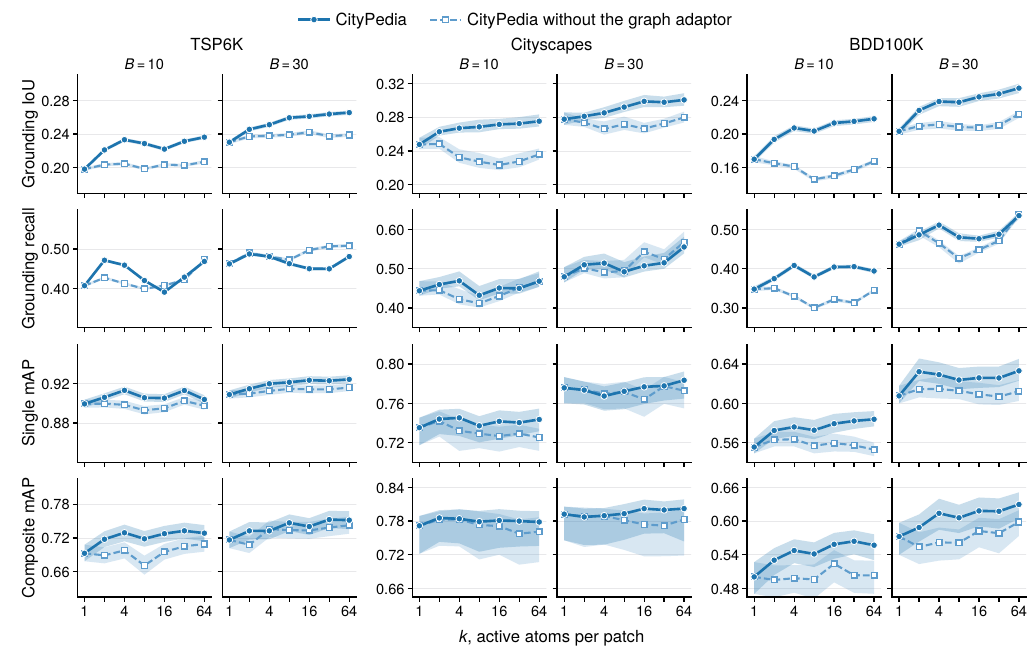}
  \caption{\textbf{CityPedia with and without the graph adaptor across the sparsity $k$, on the test set.} Rows give the four metrics of Table~\ref{tab:public-main}, and each dataset has one panel for 10 and one for 30 masked exemplars. Every $k$ uses one SAE training run, and bands give 95\% intervals over image groups. At $k=1$ the graph has no edges, so the lines coincide.}
  \label{fig:k-sweep-test}
\end{figure*}

Figure~\ref{fig:k-sweep-test} repeats the graph adaptor ablation of Section~\ref{sec:results-ablation}, run there at $k=32$, for $k$ from 1 to 64 on the test set, with one SAE training run per $k$. For $k\geq2$, macro IoU is higher with the graph adaptor in all \placeholder{36} combinations of dataset, $B$ and $k$, by \placeholder{0.014 to 0.062} with $B=10$ and by \placeholder{0.008 to 0.037} with $B=30$. Pixel recall, however, is lower in \placeholder{3} of \placeholder{18} combinations with $B=10$ and in \placeholder{12} of \placeholder{18} with $B=30$, by up to \placeholder{0.057}, and it moves up and down with $k$ for both heads. The graph adaptor changes single-class retrieval by \placeholder{$-$0.002 to +0.031} and composite retrieval by \placeholder{$-$0.003 to +0.060}, with values below zero only at $B=30$. A 95\% interval runs from the 2.5th to the 97.5th percentile of 2{,}000 bootstrap draws that resample the groups of Table~\ref{tab:public-data} in the test set with replacement and average the three exemplar draws inside each draw. The SAEs, masked exemplars and selected heads stay fixed, and the figure gives no interval for the difference. Composite retrieval averages only six or seven queries, so its bands are wide.

\subsection{A finer patch grid on three datasets}
\begin{table*}[t]
  \caption{\textbf{A finer patch grid on three datasets.} CityPedia with and without the graph adaptor on the test sets with $B$ masked exemplars, with each concept budget, patches $\times\,k$, spent on 256 patches from 224-pixel inputs or on 1{,}024 patches from 448-pixel inputs.}
  \label{tab:grid-448}
  \centering
  \footnotesize
  \setlength{\tabcolsep}{4pt}
  \begin{tabular}{@{}c@{\hspace{5pt}}c@{\hspace{5pt}}c@{\hspace{5pt}}c@{\hspace{5pt}}c@{\hspace{\tabcolsep}}*{12}{>{\columncolor{white}[1.5pt][1.5pt]}c}}
    \toprule
     &  &  &  &  & \multicolumn{4}{c}{TSP6K} & \multicolumn{4}{c}{Cityscapes} & \multicolumn{4}{c}{BDD100K} \\
    \cmidrule(lr){6-9} \cmidrule(lr){10-13} \cmidrule(lr){14-17}
    Concept & Input &  &  &  & \multicolumn{2}{c}{Grounding} & \multicolumn{2}{c}{Retrieval} & \multicolumn{2}{c}{Grounding} & \multicolumn{2}{c}{Retrieval} & \multicolumn{2}{c}{Grounding} & \multicolumn{2}{c}{Retrieval} \\
    \cmidrule(lr){6-7} \cmidrule(lr){8-9} \cmidrule(lr){10-11} \cmidrule(lr){12-13} \cmidrule(lr){14-15} \cmidrule(lr){16-17}
    budget & (px) & Patches & $k$ & Runs & IoU & Recall & Single & Composite & IoU & Recall & Single & Composite & IoU & Recall & Single & Composite \\
    \midrule
    \rowcolor{black!6}[0pt][\tabcolsep]\multicolumn{17}{@{}l}{\textbf{\boldmath CityPedia, $B=10$}} \\
    \smash{\raisebox{-0.5\dimexpr\normalbaselineskip+\aboverulesep+\belowrulesep+\cmidrulewidth\relax}[0pt][0pt]{4{,}096}} & 224 & 256 & 16 & 3 & 0.224 & 0.397 & 0.906 & 0.723 & 0.268 & 0.435 & 0.738 & 0.781 & 0.213 & 0.394 & 0.581 & 0.554 \\
    \cmidrule(l{0pt}r{0pt}){2-17}
     & 448 & 1{,}024 & 4 & 3 & 0.290 & 0.491 & 0.918 & 0.720 & 0.313 & 0.501 & 0.757 & 0.783 & 0.237 & 0.406 & 0.582 & 0.535 \\
    \cmidrule(l{0pt}r{0pt}){1-17}
    \smash{\raisebox{-0.5\dimexpr\normalbaselineskip+\aboverulesep+\belowrulesep+\cmidrulewidth\relax}[0pt][0pt]{8{,}192}} & 224 & 256 & 32 & 3 & 0.231 & 0.428 & 0.912 & 0.732 & 0.271 & 0.452 & 0.739 & 0.778 & 0.216 & 0.405 & 0.583 & 0.569 \\
    \cmidrule(l{0pt}r{0pt}){2-17}
     & 448 & 1{,}024 & 8 & 3 & 0.292 & 0.480 & 0.918 & 0.731 & 0.316 & 0.517 & 0.751 & 0.784 & 0.234 & 0.394 & 0.575 & 0.524 \\
    \cmidrule(l{0pt}r{0pt}){1-17}
    \smash{\raisebox{-0.5\dimexpr\normalbaselineskip+\aboverulesep+\belowrulesep+\cmidrulewidth\relax}[0pt][0pt]{16{,}384}} & 224 & 256 & 64 & 1 & 0.236 & 0.468 & 0.904 & 0.729 & 0.275 & 0.468 & 0.744 & 0.778 & 0.218 & 0.394 & 0.584 & 0.557 \\
    \cmidrule(l{0pt}r{0pt}){2-17}
     & 448 & 1{,}024 & 16 & 1 & 0.296 & 0.460 & 0.922 & 0.736 & 0.325 & 0.498 & 0.757 & 0.779 & 0.241 & 0.436 & 0.578 & 0.539 \\
    \midrule
    \rowcolor{black!6}[0pt][\tabcolsep]\multicolumn{17}{@{}l}{\textbf{\boldmath CityPedia without the graph adaptor, $B=10$}} \\
    \smash{\raisebox{-0.5\dimexpr\normalbaselineskip+\aboverulesep+\belowrulesep+\cmidrulewidth\relax}[0pt][0pt]{4{,}096}} & 224 & 256 & 16 & 3 & 0.200 & 0.400 & 0.895 & 0.697 & 0.218 & 0.404 & 0.722 & 0.771 & 0.149 & 0.298 & 0.558 & 0.513 \\
    \cmidrule(l{0pt}r{0pt}){2-17}
     & 448 & 1{,}024 & 4 & 3 & 0.252 & 0.447 & 0.914 & 0.717 & 0.278 & 0.472 & 0.750 & 0.779 & 0.189 & 0.339 & 0.566 & 0.515 \\
    \cmidrule(l{0pt}r{0pt}){1-17}
    \smash{\raisebox{-0.5\dimexpr\normalbaselineskip+\aboverulesep+\belowrulesep+\cmidrulewidth\relax}[0pt][0pt]{8{,}192}} & 224 & 256 & 32 & 3 & 0.206 & 0.434 & 0.901 & 0.703 & 0.225 & 0.436 & 0.722 & 0.763 & 0.159 & 0.315 & 0.560 & 0.519 \\
    \cmidrule(l{0pt}r{0pt}){2-17}
     & 448 & 1{,}024 & 8 & 3 & 0.248 & 0.424 & 0.914 & 0.732 & 0.277 & 0.468 & 0.744 & 0.781 & 0.182 & 0.320 & 0.569 & 0.516 \\
    \cmidrule(l{0pt}r{0pt}){1-17}
    \smash{\raisebox{-0.5\dimexpr\normalbaselineskip+\aboverulesep+\belowrulesep+\cmidrulewidth\relax}[0pt][0pt]{16{,}384}} & 224 & 256 & 64 & 1 & 0.207 & 0.473 & 0.898 & 0.709 & 0.236 & 0.467 & 0.725 & 0.761 & 0.168 & 0.345 & 0.553 & 0.503 \\
    \cmidrule(l{0pt}r{0pt}){2-17}
     & 448 & 1{,}024 & 16 & 1 & 0.252 & 0.437 & 0.917 & 0.725 & 0.284 & 0.479 & 0.740 & 0.766 & 0.177 & 0.319 & 0.566 & 0.525 \\
    \midrule
    \rowcolor{black!6}[0pt][\tabcolsep]\multicolumn{17}{@{}l}{\textbf{\boldmath CityPedia, $B=30$}} \\
    \smash{\raisebox{-0.5\dimexpr\normalbaselineskip+\aboverulesep+\belowrulesep+\cmidrulewidth\relax}[0pt][0pt]{4{,}096}} & 224 & 256 & 16 & 3 & 0.259 & 0.444 & 0.921 & 0.740 & 0.297 & 0.510 & 0.775 & 0.801 & 0.244 & 0.479 & 0.625 & 0.616 \\
    \cmidrule(l{0pt}r{0pt}){2-17}
     & 448 & 1{,}024 & 4 & 3 & 0.314 & 0.517 & 0.932 & 0.744 & 0.334 & 0.552 & 0.790 & 0.805 & 0.279 & 0.523 & 0.650 & 0.643 \\
    \cmidrule(l{0pt}r{0pt}){1-17}
    \smash{\raisebox{-0.5\dimexpr\normalbaselineskip+\aboverulesep+\belowrulesep+\cmidrulewidth\relax}[0pt][0pt]{8{,}192}} & 224 & 256 & 32 & 3 & 0.264 & 0.455 & 0.923 & 0.748 & 0.298 & 0.527 & 0.775 & 0.798 & 0.249 & 0.495 & 0.627 & 0.620 \\
    \cmidrule(l{0pt}r{0pt}){2-17}
     & 448 & 1{,}024 & 8 & 3 & 0.324 & 0.515 & 0.931 & 0.751 & 0.343 & 0.554 & 0.789 & 0.812 & 0.281 & 0.491 & 0.640 & 0.630 \\
    \cmidrule(l{0pt}r{0pt}){1-17}
    \smash{\raisebox{-0.5\dimexpr\normalbaselineskip+\aboverulesep+\belowrulesep+\cmidrulewidth\relax}[0pt][0pt]{16{,}384}} & 224 & 256 & 64 & 1 & 0.265 & 0.481 & 0.924 & 0.752 & 0.301 & 0.555 & 0.783 & 0.802 & 0.254 & 0.535 & 0.633 & 0.630 \\
    \cmidrule(l{0pt}r{0pt}){2-17}
     & 448 & 1{,}024 & 16 & 1 & 0.332 & 0.515 & 0.935 & 0.753 & 0.353 & 0.547 & 0.798 & 0.811 & 0.284 & 0.515 & 0.636 & 0.643 \\
    \midrule
    \rowcolor{black!6}[0pt][\tabcolsep]\multicolumn{17}{@{}l}{\textbf{\boldmath CityPedia without the graph adaptor, $B=30$}} \\
    \smash{\raisebox{-0.5\dimexpr\normalbaselineskip+\aboverulesep+\belowrulesep+\cmidrulewidth\relax}[0pt][0pt]{4{,}096}} & 224 & 256 & 16 & 3 & 0.238 & 0.479 & 0.914 & 0.728 & 0.267 & 0.525 & 0.766 & 0.782 & 0.208 & 0.460 & 0.611 & 0.583 \\
    \cmidrule(l{0pt}r{0pt}){2-17}
     & 448 & 1{,}024 & 4 & 3 & 0.295 & 0.507 & 0.928 & 0.742 & 0.315 & 0.538 & 0.787 & 0.800 & 0.246 & 0.483 & 0.633 & 0.631 \\
    \cmidrule(l{0pt}r{0pt}){1-17}
    \smash{\raisebox{-0.5\dimexpr\normalbaselineskip+\aboverulesep+\belowrulesep+\cmidrulewidth\relax}[0pt][0pt]{8{,}192}} & 224 & 256 & 32 & 3 & 0.236 & 0.518 & 0.915 & 0.730 & 0.271 & 0.526 & 0.766 & 0.776 & 0.212 & 0.473 & 0.606 & 0.583 \\
    \cmidrule(l{0pt}r{0pt}){2-17}
     & 448 & 1{,}024 & 8 & 3 & 0.294 & 0.508 & 0.928 & 0.745 & 0.318 & 0.550 & 0.785 & 0.802 & 0.241 & 0.462 & 0.625 & 0.611 \\
    \cmidrule(l{0pt}r{0pt}){1-17}
    \smash{\raisebox{-0.5\dimexpr\normalbaselineskip+\aboverulesep+\belowrulesep+\cmidrulewidth\relax}[0pt][0pt]{16{,}384}} & 224 & 256 & 64 & 1 & 0.239 & 0.508 & 0.916 & 0.743 & 0.280 & 0.568 & 0.773 & 0.783 & 0.224 & 0.538 & 0.612 & 0.598 \\
    \cmidrule(l{0pt}r{0pt}){2-17}
     & 448 & 1{,}024 & 16 & 1 & 0.300 & 0.521 & 0.928 & 0.750 & 0.324 & 0.573 & 0.792 & 0.801 & 0.242 & 0.476 & 0.615 & 0.613 \\
    \bottomrule
  \end{tabular}
\end{table*}

Table~\ref{tab:grid-448} repeats the patch grid trade of Table~\ref{tab:grid-main} in Section~\ref{sec:results-ablation} on all three test sets for CityPedia with and without the graph adaptor, with $B=10$ and $B=30$ masked exemplars and concept budgets of 4{,}096, 8{,}192 and 16{,}384, where the rows at 16{,}384 use one SAE training run.
In all 36 combinations of dataset, head, $B$ and budget, 1{,}024 patches from 448-pixel inputs reach a higher macro IoU than 256 patches from 224-pixel inputs, by 0.009 to 0.067, and at 8{,}192 every paired interval of this difference, which computes both sides on the same bootstrap draws, lies above zero.
With 448-pixel inputs, however, pixel recall is lower in 11 combinations, all at 8{,}192 or 16{,}384, by up to 0.062. Retrieval is lower mostly for CityPedia with $B=10$ on BDD100K, which has both single-class losses, at 8{,}192 and 16{,}384, and composite losses of 0.019, 0.045 and 0.018 at all three budgets, while the three other composite losses are at most 0.003.
At 8{,}192 the paired interval lies below zero for four of the five pixel recall losses and for both retrieval losses of CityPedia with $B=10$ on BDD100K.

\subsection{Token source in the VLM backbone}
\begin{table*}[t]
  \caption{\textbf{Choice of layer in the VLM backbone.} CityPedia with and without the graph adaptor on the test set with $B$ masked exemplars and SAEs ($k=32$) trained on block 11 of CLIP ViT-L/14 or on the default block 22 (Table~\ref{tab:backbone-config}), counted from zero. The block-22 rows of CityPedia are those of Tables~\ref{tab:public-main} and~\ref{tab:public-main-30}.}
  \label{tab:layer-choice}
  \centering
  \footnotesize
  \setlength{\tabcolsep}{4pt}
  \begin{tabular}{@{}cl*{12}{>{\columncolor{white}[1.5pt][1.5pt]}c}}
    \toprule
     &  & \multicolumn{4}{c}{TSP6K} & \multicolumn{4}{c}{Cityscapes} & \multicolumn{4}{c}{BDD100K} \\
    \cmidrule(lr){3-6} \cmidrule(lr){7-10} \cmidrule(lr){11-14}
     &  & \multicolumn{2}{c}{Grounding} & \multicolumn{2}{c}{Retrieval} & \multicolumn{2}{c}{Grounding} & \multicolumn{2}{c}{Retrieval} & \multicolumn{2}{c}{Grounding} & \multicolumn{2}{c}{Retrieval} \\
    \cmidrule(lr){3-4} \cmidrule(lr){5-6} \cmidrule(lr){7-8} \cmidrule(lr){9-10} \cmidrule(lr){11-12} \cmidrule(lr){13-14}
    Graph adaptor & Block & IoU & Recall & Single & Composite & IoU & Recall & Single & Composite & IoU & Recall & Single & Composite \\
    \midrule
    \rowcolor{black!6}[0pt][\tabcolsep]\multicolumn{14}{@{}l}{\textbf{\boldmath $B=10$}} \\
    \raisebox{-0.5\dimexpr\normalbaselineskip+\aboverulesep+\belowrulesep+\cmidrulewidth\relax}[0pt][0pt]{$\checkmark$} & 22 & 0.231 & 0.428 & 0.912 & 0.732 & 0.271 & 0.452 & 0.739 & 0.778 & 0.216 & 0.405 & 0.583 & 0.569 \\
    \cmidrule(l{0pt}r{0pt}){2-14}
     & 11 & 0.215 & 0.390 & 0.892 & 0.669 & 0.253 & 0.556 & 0.689 & 0.743 & 0.210 & 0.421 & 0.551 & 0.482 \\
    \cmidrule(l{0pt}r{0pt}){1-14}
    \raisebox{-0.5\dimexpr\normalbaselineskip+\aboverulesep+\belowrulesep+\cmidrulewidth\relax}[0pt][0pt]{--} & 22 & 0.206 & 0.434 & 0.901 & 0.703 & 0.225 & 0.436 & 0.722 & 0.763 & 0.159 & 0.315 & 0.560 & 0.519 \\
    \cmidrule(l{0pt}r{0pt}){2-14}
     & 11 & 0.196 & 0.423 & 0.883 & 0.647 & 0.223 & 0.530 & 0.675 & 0.715 & 0.180 & 0.398 & 0.539 & 0.470 \\
    \midrule
    \rowcolor{black!6}[0pt][\tabcolsep]\multicolumn{14}{@{}l}{\textbf{\boldmath $B=30$}} \\
    \raisebox{-0.5\dimexpr\normalbaselineskip+\aboverulesep+\belowrulesep+\cmidrulewidth\relax}[0pt][0pt]{$\checkmark$} & 22 & 0.264 & 0.455 & 0.923 & 0.748 & 0.298 & 0.527 & 0.775 & 0.798 & 0.249 & 0.495 & 0.627 & 0.620 \\
    \cmidrule(l{0pt}r{0pt}){2-14}
     & 11 & 0.256 & 0.468 & 0.903 & 0.685 & 0.273 & 0.520 & 0.717 & 0.761 & 0.241 & 0.538 & 0.587 & 0.547 \\
    \cmidrule(l{0pt}r{0pt}){1-14}
    \raisebox{-0.5\dimexpr\normalbaselineskip+\aboverulesep+\belowrulesep+\cmidrulewidth\relax}[0pt][0pt]{--} & 22 & 0.236 & 0.518 & 0.915 & 0.730 & 0.271 & 0.526 & 0.766 & 0.776 & 0.212 & 0.473 & 0.606 & 0.583 \\
    \cmidrule(l{0pt}r{0pt}){2-14}
     & 11 & 0.225 & 0.502 & 0.898 & 0.686 & 0.251 & 0.544 & 0.712 & 0.748 & 0.218 & 0.536 & 0.579 & 0.527 \\
    \bottomrule
  \end{tabular}
\end{table*}

The main results use one intermediate block of CLIP ViT-L/14 (Appendix~\ref{app:implementation}), block 22 of 24 counted from zero (Table~\ref{tab:backbone-config}). Table~\ref{tab:layer-choice} compares it with block 11, in the middle of the network, for which we train SAEs of the same setting ($M=16{,}384$, $k=32$, three SAE training runs) and repeat the test-set evaluation of Tables~\ref{tab:public-main} and~\ref{tab:public-main-30}. With $B=10$, CityPedia on block 11 is lower on all three datasets, by 0.006 to 0.018 macro IoU, 0.020 to 0.050 single-class mAP and 0.035 to 0.087 composite mAP, and with $B=30$ it is lower on the same metrics and datasets. Each of these differences has the same sign in all three SAE training runs, although we computed no paired interval for them. Pixel recall has no consistent order between the blocks. Without the graph adaptor, block 11 grounds higher on BDD100K at both budgets, while its retrieval there stays lower. With $B=10$, CityPedia on block 11 reaches 0.689 and 0.551 single-class mAP on Cityscapes and BDD100K, below the 0.716 and 0.561 of zero-shot retrieval with CLIP in all three SAE training runs, and its composite mAP on BDD100K also falls below that of zero-shot retrieval in the mean. Only block 11 was compared, so these results do not show that block 22 is the best block of CLIP.

\subsection{Global information in the SAE}
\begin{table*}[t]
  \caption{\textbf{Global prior in the SAE.} CityPedia with 30 masked exemplars on the test set, with SAEs ($k=32$) that change how the class token and the image-level part of the patch tokens enter training. The reference row is a separate, earlier training of an SAE of the same size on the class token and the patch tokens, and its values differ slightly from the corresponding $B=30$ results in Table~\ref{tab:public-main-30}.}
  \label{tab:global-info}
  \centering
  \footnotesize
  \setlength{\tabcolsep}{2.5pt}
  \begin{tabular}{@{}>{\raggedright\arraybackslash\hangindent=1em\hangafter=1}p{2.14in}*{12}{c}@{}}
    \toprule
     & \multicolumn{4}{c}{TSP6K} & \multicolumn{4}{c}{Cityscapes} & \multicolumn{4}{c}{BDD100K} \\
    \cmidrule(lr){2-5} \cmidrule(lr){6-9} \cmidrule(lr){10-13}
     & \multicolumn{2}{c}{Grounding} & \multicolumn{2}{c}{Retrieval} & \multicolumn{2}{c}{Grounding} & \multicolumn{2}{c}{Retrieval} & \multicolumn{2}{c}{Grounding} & \multicolumn{2}{c}{Retrieval} \\
    \cmidrule(lr){2-3} \cmidrule(lr){4-5} \cmidrule(lr){6-7} \cmidrule(lr){8-9} \cmidrule(lr){10-11} \cmidrule(lr){12-13}
    SAE & IoU & Recall & Single & Composite & IoU & Recall & Single & Composite & IoU & Recall & Single & Composite \\
    \midrule
    \rowcolor{black!6}[0pt][\tabcolsep]\multicolumn{13}{@{}l}{\textbf{Reference SAE, class token and patch tokens reconstructed}} \\
    Reference & 0.264 & 0.449 & 0.926 & 0.746 & 0.297 & 0.538 & 0.774 & 0.795 & 0.250 & 0.505 & 0.629 & 0.615 \\
    \midrule
    \rowcolor{black!6}[0pt][\tabcolsep]\multicolumn{13}{@{}l}{\textbf{Residual-stream rows, patch tokens as input}} \\
    Patch tokens only & 0.263 & 0.451 & 0.924 & 0.747 & 0.297 & 0.517 & 0.779 & 0.800 & 0.250 & 0.488 & 0.632 & 0.623 \\
    Image mean subtracted, then restored & 0.263 & 0.468 & 0.924 & 0.745 & 0.294 & 0.501 & 0.775 & 0.788 & 0.244 & 0.499 & 0.628 & 0.613 \\
    Rank-32 class-token prediction subtracted & 0.263 & 0.454 & 0.925 & 0.739 & 0.297 & 0.518 & 0.771 & 0.788 & 0.246 & 0.496 & 0.631 & 0.621 \\
    Encoder conditioned on the class token & 0.261 & 0.450 & 0.921 & 0.748 & 0.298 & 0.500 & 0.781 & 0.796 & 0.250 & 0.519 & 0.630 & 0.622 \\
    Encoder conditioned on another image's class token & 0.263 & 0.450 & 0.925 & 0.751 & 0.297 & 0.512 & 0.782 & 0.809 & 0.250 & 0.525 & 0.631 & 0.619 \\
    Patch loss plus frozen global teacher loss & 0.262 & 0.449 & 0.925 & 0.744 & 0.298 & 0.540 & 0.780 & 0.804 & 0.246 & 0.507 & 0.626 & 0.624 \\
    \midrule
    \rowcolor{black!6}[0pt][\tabcolsep]\multicolumn{13}{@{}l}{\textbf{Value-projected rows, last-block value projection as input}} \\
    Projected tokens only & 0.252 & 0.459 & 0.923 & 0.746 & 0.285 & 0.523 & 0.763 & 0.782 & 0.239 & 0.504 & 0.628 & 0.628 \\
    Projected tokens with the global token & 0.252 & 0.458 & 0.916 & 0.742 & 0.285 & 0.526 & 0.769 & 0.797 & 0.238 & 0.506 & 0.624 & 0.611 \\
    Projected tokens, mean subtracted & 0.250 & 0.445 & 0.923 & 0.742 & 0.283 & 0.524 & 0.772 & 0.793 & 0.238 & 0.493 & 0.632 & 0.634 \\
    Projected tokens, global direction removed & 0.250 & 0.445 & 0.921 & 0.740 & 0.286 & 0.527 & 0.773 & 0.775 & 0.240 & 0.510 & 0.634 & 0.628 \\
    \bottomrule
  \end{tabular}
\end{table*}

The SAE of the main results reconstructs the class token together with the patch tokens (Appendix~\ref{app:implementation}), and Table~\ref{tab:global-info} tests whether more global information in the patch codes changes grounding or retrieval, in residual-stream rows that drop, subtract, predict or condition on it and in value-projected rows that encode the patch tokens after the value projection of the last block. A variant is better when it gains more than 0.01 macro IoU or pixel recall, or 0.02 mAP, with its 95\% interval above zero and the same sign in all three exemplar draws, on two of three datasets and the reverse on none, by a rule fixed before the results. No variant is better in macro IoU or in single-class or composite mAP in four settings, with or without the graph adaptor and with 10 or 30 masked exemplars, of which the table prints CityPedia with 30. The value-projected rows lose 0.010 to 0.023 macro IoU on two or more datasets in every setting except 10 exemplars without the graph adaptor, while the residual-stream rows stay within 0.006 macro IoU and 0.008 single-class mAP of the reference. In that setting the projected tokens alone or with the global token gain 0.025 to 0.045 pixel recall on two or three datasets at a macro IoU change of $-$0.009 to +0.003, whereas the encoder conditioned on the class token there, and patch tokens only with 30 exemplars without the graph adaptor, lose 0.016 to 0.051 on two datasets. The graph adaptor raises macro IoU for every row and dataset, by 0.019 to 0.041 with 30 exemplars and 0.023 to 0.061 with 10, as point differences. With one SAE training run, intervals over test images only and one backbone, CLIP ViT-L/14, these results do not show that global information cannot help.

\subsection{Text queries without masks}
\label{app:text-queries}
\begin{table*}[t]
  \caption{\textbf{Text queries without masks.} Each class name is read on the test set as zero-shot retrieval, by cosine with the patch tokens, through SAE prototypes ($k=32$), or through a k-means codebook of 16{,}384 centers with 32 or 4 codes per patch in place of the SAE. The upper block scores the raw cosine and uses no labels, and the lower block calibrates it with labels of the two other datasets. Only the SAE prototype rows use the SAE. Zero-shot retrieval is in italics.}
  \label{tab:text-probing}
  \centering
  \footnotesize
  \setlength{\tabcolsep}{4pt}
  \begin{tabular}{@{}l*{12}{c}@{}}
    \toprule
     & \multicolumn{4}{c}{TSP6K} & \multicolumn{4}{c}{Cityscapes} & \multicolumn{4}{c}{BDD100K} \\
    \cmidrule(lr){2-5} \cmidrule(lr){6-9} \cmidrule(lr){10-13}
     & \multicolumn{2}{c}{Grounding} & \multicolumn{2}{c}{Retrieval} & \multicolumn{2}{c}{Grounding} & \multicolumn{2}{c}{Retrieval} & \multicolumn{2}{c}{Grounding} & \multicolumn{2}{c}{Retrieval} \\
    \cmidrule(lr){2-3} \cmidrule(lr){4-5} \cmidrule(lr){6-7} \cmidrule(lr){8-9} \cmidrule(lr){10-11} \cmidrule(lr){12-13}
    Query & IoU & Recall & Single & Composite & IoU & Recall & Single & Composite & IoU & Recall & Single & Composite \\
    \midrule
    \rowcolor{black!6}[0pt][\tabcolsep]\multicolumn{13}{@{}l}{\textbf{Raw cosine, no labels}} \\
    Zero-shot retrieval & -- & -- & \textit{0.854} & \textit{0.615} & -- & -- & \textit{0.677} & \textit{0.691} & -- & -- & \textit{0.563} & \textit{0.488} \\
    Patch-text cosine & 0.127 & 0.319 & 0.870 & 0.609 & 0.161 & 0.421 & 0.752 & 0.716 & 0.147 & 0.425 & 0.626 & 0.452 \\
    SAE prototypes & 0.129 & 0.279 & 0.888 & 0.679 & 0.201 & 0.395 & 0.755 & 0.738 & 0.188 & 0.380 & 0.654 & 0.501 \\
    k-means, 32 codes per patch & 0.139 & 0.312 & 0.888 & 0.675 & 0.199 & 0.416 & 0.776 & 0.734 & 0.190 & 0.417 & 0.657 & 0.504 \\
    k-means, 4 codes per patch & 0.143 & 0.326 & 0.887 & 0.657 & 0.191 & 0.428 & 0.776 & 0.726 & 0.175 & 0.427 & 0.655 & 0.501 \\
    \midrule
    \rowcolor{black!6}[0pt][\tabcolsep]\multicolumn{13}{@{}l}{\textbf{Calibrated with labels of the two other datasets}} \\
    Patch-text cosine & 0.072 & 0.642 & 0.869 & 0.609 & 0.101 & 0.581 & 0.749 & 0.715 & 0.105 & 0.632 & 0.624 & 0.453 \\
    SAE prototypes & 0.073 & 0.624 & 0.887 & 0.679 & 0.130 & 0.588 & 0.754 & 0.739 & 0.093 & 0.752 & 0.652 & 0.500 \\
    k-means, 32 codes per patch & 0.082 & 0.614 & 0.887 & 0.674 & 0.134 & 0.620 & 0.773 & 0.734 & 0.107 & 0.718 & 0.653 & 0.503 \\
    k-means, 4 codes per patch & 0.081 & 0.614 & 0.885 & 0.658 & 0.127 & 0.618 & 0.772 & 0.725 & 0.109 & 0.701 & 0.652 & 0.501 \\
    \bottomrule
  \end{tabular}
\end{table*}

Table~\ref{tab:text-probing} queries the test set with class names and no masked exemplar, as zero-shot retrieval does, through the stored codes of the three CLIP SAEs of Table~\ref{tab:public-main} ($k=32$) and through three controls that do not use the SAE: patch-text cosine and k-means with 32 and with 4 codes per patch. The single-class zero-shot baseline here uses ``a photo of a \{class\}.'', a different prompt from Table~\ref{tab:public-main}, so its baseline values differ. In the lower block, the score of each row passes through a sigmoid whose two parameters are fit on the masked exemplars of the two other datasets.
The prototype of an atom is the unit-length activation-weighted mean of the training-split patch tokens on which it is active, each mapped into the CLIP text space through the value path of the last attention block. A patch scores the cosine between the prompt ``a photo of a \{class\}.'' and the activation-weighted sum of the prototypes of its atoms, images are ranked by the score of Equation~\ref{eq:retrieval}, and raw grounding assigns each patch its highest-scoring class. Calibrated grounding instead thresholds each class probability at $0.5$.
SAE prototypes retrieve single classes above zero-shot retrieval with the same prompt on every dataset and in each of the three SAE training runs, by 0.034, 0.078 and 0.091 mAP in the mean.
On Cityscapes and BDD100K their 0.755 and 0.654 mAP also exceed the \placeholder{0.739} and \placeholder{0.583} of CityPedia with 10 masked exemplars in Table~\ref{tab:public-main}, a difference for which we computed no paired interval, while CityPedia leads in single-class retrieval on TSP6K and on all three datasets in grounding (0.216 to 0.271 against 0.129 to 0.201 macro IoU) and composite retrieval.
In single-class retrieval a k-means codebook of the same size with 32 codes per patch does as well as the SAE prototypes on TSP6K and BDD100K and better on Cityscapes in the mean, and patch-text cosine also exceeds CityPedia on Cityscapes and BDD100K, so this retrieval shows no advantage of the SAE. Against patch-text cosine, SAE prototypes ground higher on Cityscapes and BDD100K and are level on TSP6K, while in single-class retrieval they are clearly higher only on BDD100K. We did not test class names together with masked exemplars.

\subsection{Transfer across datasets}
\begin{table*}[t]
  \caption{\textbf{Generalization across datasets.} CityPedia with and without the graph adaptor and the dense patch probe on the test sets with 30 masked exemplars, scored on the 17 classes common to the three datasets. Each band tests one dataset, and each row names the source dataset whose SAE and masked exemplars build the heads, so the first row of a band is in domain.}
  \label{tab:transfer-test}
  \centering
  \footnotesize
  \setlength{\tabcolsep}{4pt}
  \begin{tabular}{@{}l*{12}{>{\columncolor{white}[1.5pt][1.5pt]}c}}
    \toprule
     & \multicolumn{8}{c}{CityPedia} &  &  &  &  \\
    \cmidrule(lr){2-9}
     & \multicolumn{4}{c}{With the graph adaptor} & \multicolumn{4}{c}{Without the graph adaptor} & \multicolumn{4}{c}{Dense patch probe} \\
    \cmidrule(lr){2-5} \cmidrule(lr){6-9} \cmidrule(lr){10-13}
     & \multicolumn{2}{c}{Grounding} & \multicolumn{2}{c}{Retrieval} & \multicolumn{2}{c}{Grounding} & \multicolumn{2}{c}{Retrieval} & \multicolumn{2}{c}{Grounding} & \multicolumn{2}{c}{Retrieval} \\
    \cmidrule(lr){2-3} \cmidrule(lr){4-5} \cmidrule(lr){6-7} \cmidrule(lr){8-9} \cmidrule(lr){10-11} \cmidrule(lr){12-13}
    Source & IoU & Recall & Single & Composite & IoU & Recall & Single & Composite & IoU & Recall & Single & Composite \\
    \midrule
    \rowcolor{black!6}[0pt][\tabcolsep]\multicolumn{13}{@{}l}{\textbf{Tested on TSP6K}} \\
    TSP6K (in domain) & 0.262 & 0.453 & 0.911 & 0.748 & 0.235 & 0.531 & 0.902 & 0.730 & 0.206 & 0.606 & 0.905 & 0.759 \\
    Cityscapes & 0.175 & 0.349 & 0.866 & 0.707 & 0.150 & 0.336 & 0.853 & 0.688 & 0.164 & 0.418 & 0.880 & 0.717 \\
    BDD100K & 0.150 & 0.411 & 0.815 & 0.698 & 0.135 & 0.417 & 0.805 & 0.682 & 0.142 & 0.397 & 0.817 & 0.712 \\
    \midrule
    \rowcolor{black!6}[0pt][\tabcolsep]\multicolumn{13}{@{}l}{\textbf{Tested on Cityscapes}} \\
    Cityscapes (in domain) & 0.320 & 0.545 & 0.819 & 0.798 & 0.293 & 0.544 & 0.810 & 0.776 & 0.265 & 0.610 & 0.824 & 0.798 \\
    TSP6K & 0.214 & 0.375 & 0.810 & 0.809 & 0.187 & 0.428 & 0.798 & 0.776 & 0.172 & 0.429 & 0.810 & 0.791 \\
    BDD100K & 0.241 & 0.502 & 0.764 & 0.770 & 0.206 & 0.488 & 0.748 & 0.752 & 0.203 & 0.458 & 0.764 & 0.765 \\
    \midrule
    \rowcolor{black!6}[0pt][\tabcolsep]\multicolumn{13}{@{}l}{\textbf{Tested on BDD100K}} \\
    BDD100K (in domain) & 0.271 & 0.541 & 0.674 & 0.620 & 0.232 & 0.518 & 0.653 & 0.583 & 0.229 & 0.493 & 0.670 & 0.614 \\
    TSP6K & 0.178 & 0.337 & 0.676 & 0.551 & 0.154 & 0.380 & 0.660 & 0.515 & 0.147 & 0.410 & 0.672 & 0.593 \\
    Cityscapes & 0.254 & 0.467 & 0.697 & 0.593 & 0.206 & 0.440 & 0.674 & 0.562 & 0.205 & 0.503 & 0.710 & 0.608 \\
    \bottomrule
  \end{tabular}
\end{table*}

\begin{figure*}[t]
  \centering
  \includegraphics[width=\linewidth]{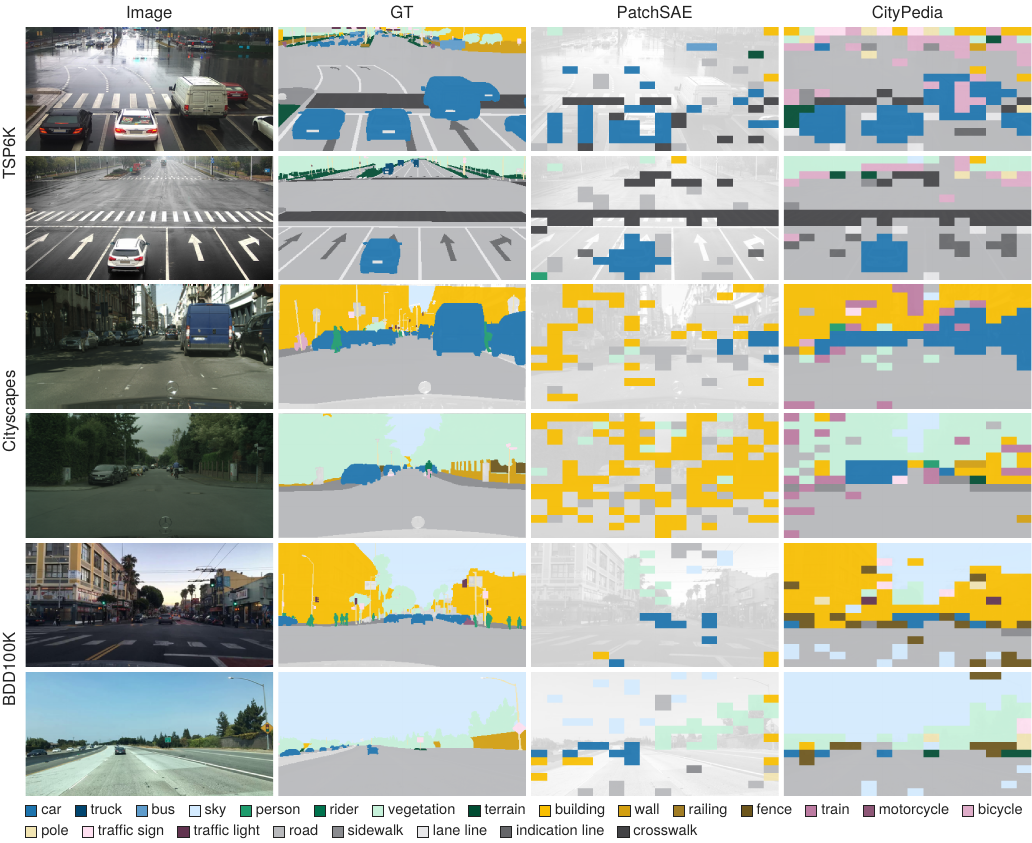}
  \caption{\textbf{More concept grounding examples.} We provide more visualizations of concept grounding. Each patch takes the color of its class, and a patch without a class shows the image in light gray. PatchSAE uses the best single atom per class with a threshold, and CityPedia the heads with the graph adaptor, both on the same SAE ($k=32$) and the same 10 masked exemplars.}
  \label{fig:public-grounding-full}
\end{figure*}

In Table~\ref{tab:transfer-test}, each head is fit on 30 masked exemplars of a source dataset, with the settings its own rule chose on the source validation split, and is applied to another dataset with no label or selection there. For CityPedia, the SAE of the source dataset encodes the test images. Only the 17 classes common to the three datasets are scored, so the in-domain rows differ from Table~\ref{tab:public-main-30}. All three heads lose grounding on all six transfer pairs, by 0.017 to 0.112 macro IoU for CityPedia, 0.026 to 0.106 without the graph adaptor and 0.024 to 0.093 for the dense patch probe, a logistic probe per class with an $\ell_2$ penalty, fit on the same masked exemplars to the unit-length CLIP patch tokens without an SAE, while pixel recall of both CityPedia variants falls on every pair and the single-class mAP of CityPedia changes by $-$0.096 to +0.023. Road, which TSP6K defines differently, stays in the macro. After transfer, CityPedia grounds above the dense patch probe on all six pairs, by 0.008 to 0.049 macro IoU in the mean, although this lead is smaller than in domain on five pairs and its pixel recall and composite mAP are each lower than the probe's on four. Without the graph adaptor, the macro IoU difference to the probe has no consistent sign ($-$0.014 to +0.015), and we computed no paired interval for these differences. The composite queries and their positive and negative images are those of Table~\ref{tab:public-main-30}, and on them CityPedia after transfer stays above zero-shot retrieval with CLIP on all six pairs. In single-class retrieval on the common classes, zero-shot retrieval with CLIP reaches \placeholder{0.828}, \placeholder{0.762} and \placeholder{0.612} mAP on TSP6K, Cityscapes and BDD100K, and CityPedia after transfer stays above it for heads fit on TSP6K or Cityscapes, while heads fit on BDD100K are level with it on Cityscapes and below it on TSP6K.

To examine whether cross-dataset differences precede SAE training, we probe the frozen VLM patch tokens. On training-split images, a linear probe tells each pair of datasets apart from the frozen VLM patch tokens of a single class with median balanced accuracy \placeholder{0.965 to 0.989} on CLIP and \placeholder{0.966 to 0.993} on PE-Core, where chance is 0.5, so the datasets already differ in these tokens before any SAE is trained. The dense patch probe, which trains no SAE, also loses grounding on every pair, on the test set with CLIP and on the validation split by \placeholder{0.034 to 0.107} macro IoU with CLIP and \placeholder{0.034 to 0.093} with PE-Core. The linear probe does not separate a shift added by the backbone from a real difference in appearance between the datasets, and these results do not isolate what the SAE adds to the loss of CityPedia.

\subsection{Qualitative results}
These figures show examples behind Figure~\ref{fig:public-grounding} and Table~\ref{tab:public-main}, retrieval rankings behind the Composite column of Table~\ref{tab:public-main-30} and the NYC grounding heads from the fit of Table~\ref{tab:nyc-retrieval}.

\paragraph{Grounding maps.}
In Figure~\ref{fig:public-grounding-full}, a rule fixed before any map was viewed picks the test images with the largest gain in label agreement of CityPedia over PatchSAE, the best-atom readout that trains no head, leaving out those shown in Figure~\ref{fig:public-grounding}. Label agreement is the share of patches with an annotated class that receive that class. Over all test images it is 0.66, 0.76 and 0.69 for CityPedia and 0.24, 0.24 and 0.26 for PatchSAE, which is low mostly because it leaves patches without a class. This display measure is not the IoU of Table~\ref{tab:public-main}.

\begin{figure*}[t]
  \centering
  \includegraphics[width=\linewidth]{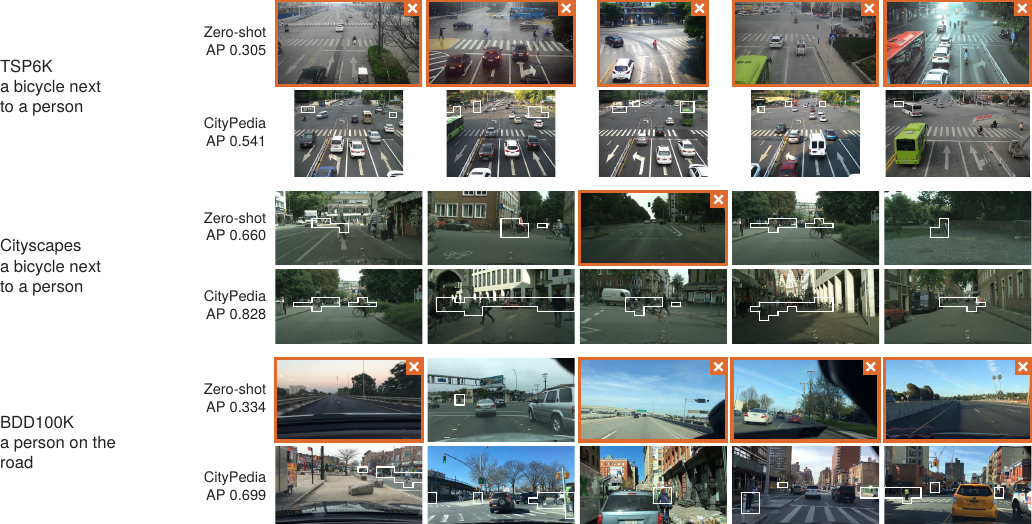}
  \caption{\textbf{Composite queries ranked by zero-shot retrieval with CLIP and by CityPedia.} By a fixed rule, each dataset shows the composite query of Table~\ref{tab:public-main-30} with the largest AP gain of CityPedia over zero-shot retrieval with CLIP. Each row gives the five top test images of one method and the AP of its ranking, with $B=30$ and one SAE training run for CityPedia. An orange frame marks an image that is not relevant under the dataset labels, which count a cyclist as a rider and not a person. A white outline marks the labeled query region.}
  \label{fig:retrieval-examples}
\end{figure*}

\paragraph{Retrieval rankings.}
In Figure~\ref{fig:retrieval-examples}, a rule fixed before any image was viewed picks, for each public dataset, the composite query of Table~\ref{tab:public-main-30} with the largest AP gain of CityPedia over zero-shot retrieval with CLIP. Each CityPedia row is the ranking of one SAE training run and one exemplar draw. In the top five, zero-shot retrieval returns \placeholder{5, 1 and 4} images that are not relevant on TSP6K, Cityscapes and BDD100K, and CityPedia returns none. Relevance follows the evaluation labels, under which a person on a bicycle is a rider and not a person, so the images of cyclists that zero-shot retrieval returns for ``a bicycle next to a person'' count as not relevant. These rows illustrate rankings, and Table~\ref{tab:public-main-30} measures them.

\begin{figure*}[t]
  \centering
  \includegraphics[width=\linewidth]{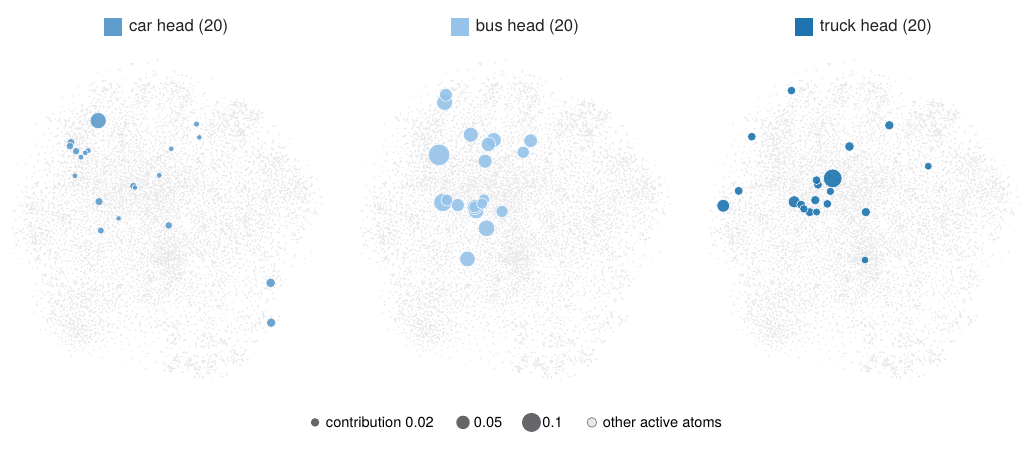}
  \caption{\textbf{Core atoms of the three NYC vehicle heads.} A t-SNE of decoder directions places each atom. Gray atoms are active in the vehicle pseudo-masks. Colored atoms are the 20 largest contributors to each grounding head from the fit of Table~\ref{tab:nyc-retrieval}, sized by contribution.}
  \label{fig:concept-map}
\end{figure*}

\paragraph{Visualization of fitted label heads.}
Car, bus and truck are vehicles that differ in detail, and Figure~\ref{fig:concept-map} shows the atoms their grounding heads from the fit of Table~\ref{tab:nyc-retrieval} rely on most. In the NYC SAE ($k=32$), 11{,}124 atoms have a positive mean activation inside the SAM~3 pseudo-masks of these classes on the 400 frames the heads are fit on, and the three heads use 315, 65 and 112 of them. Ranked by contribution, the head weight times the atom's mean activation inside the class pseudo-masks, the 20 largest carry 36\%, 76\% and 56\% of the total contribution of the car, bus and truck heads, and none is among the 20 largest of two heads. Across all used atoms, the truck head shares 20 atoms with the car head and 16 with the bus head, while car and bus share one and none serves all three, and these shared atoms carry 7\%, 15\% and 27\% of the contribution of the car, bus and truck heads. We read this as related classes drawing partly on common atoms while each head relies mostly on atoms of its own, which fits our use of the atoms in the stored codes as the starting point for visual analysis.

\subsection{Further results on New York City}
These studies extend Section~\ref{sec:discoveries}, use February and March 2023 and the CLIP SAE with $k=32$ unless stated, and follow the review protocol of Section~\ref{app:implementation}.

\begin{figure*}[t]
  \centering
  \includegraphics[width=\linewidth]{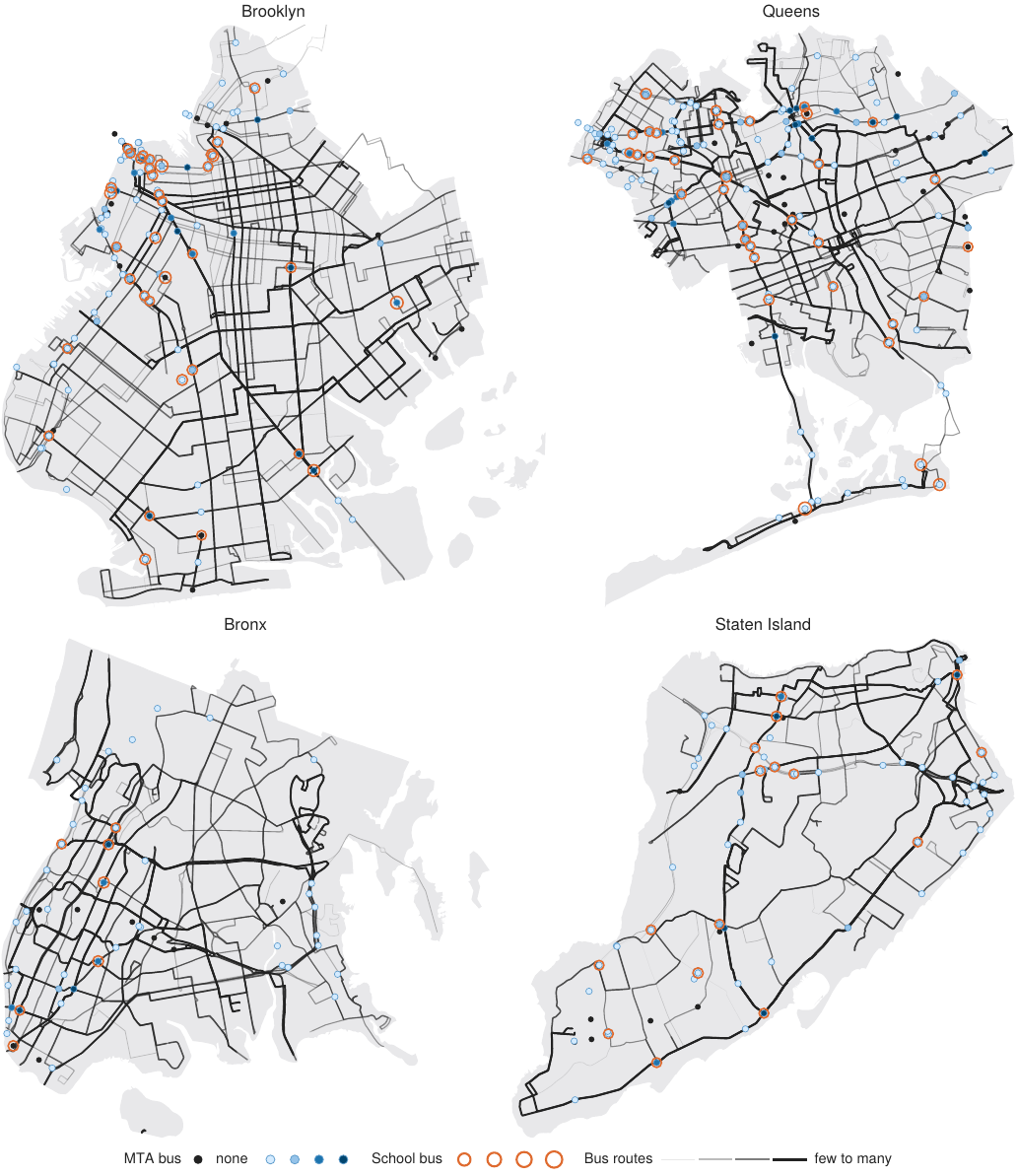}
  \caption{\textbf{The MTA bus and school bus queries in the other four boroughs.} Brooklyn, Queens, the Bronx and Staten Island are drawn as in Figure~\ref{fig:nyc-boroughs}, with north up and each at its own scale. A dot is darker blue for a larger share of the camera's frames among the top 30{,}000 of the MTA bus query, and black for none. An orange ring marks a camera with frames among the 300 top school bus frames, larger for more frames. The lines are MTA bus routes, darker with more weekday trips. Colors are scaled within each borough.}
  \label{fig:nyc-boroughs-other}
\end{figure*}

\begin{figure*}[t]
  \centering
  \includegraphics[width=\linewidth]{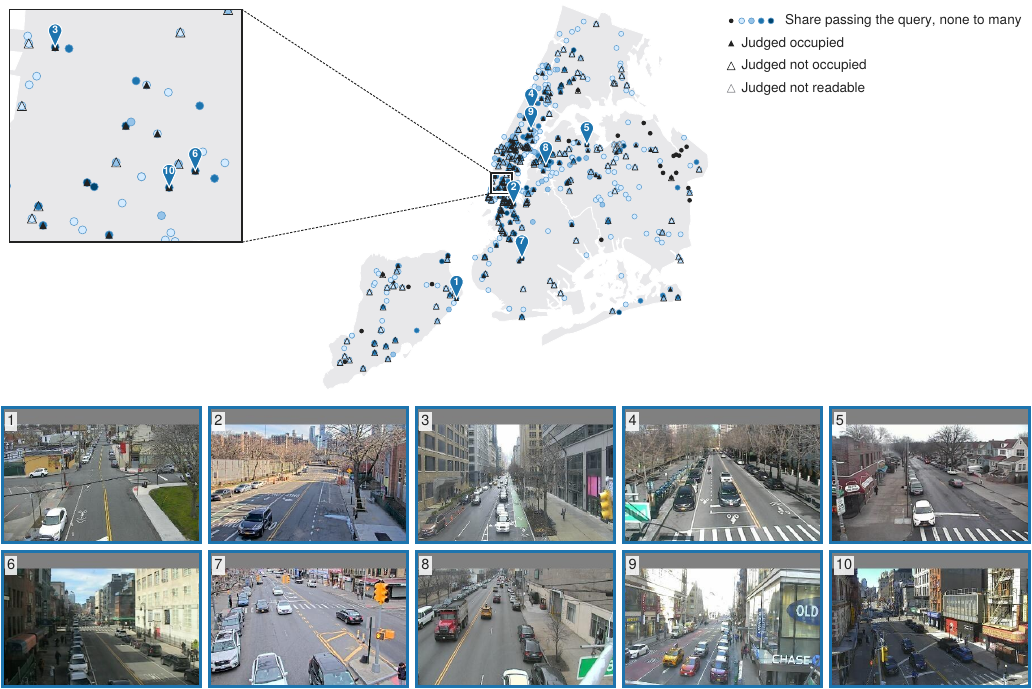}
  \caption{\textbf{Street parking with judged frames.} Dots give each camera's share of frame pairs passing the query, black for none, and filled triangles mark curbs judged occupied. Pins mark the ten cameras with the largest share among those whose judged pair passes the query and was judged occupied. Below is one frame of each pair, numbered as the pins, and the view at left enlarges Lower Manhattan.}
  \label{fig:nyc-street-parking}
\end{figure*}

\paragraph{The other four boroughs.}
Figure~\ref{fig:nyc-boroughs-other} extends the Manhattan map of Figure~\ref{fig:nyc-boroughs} to the other four boroughs. Citywide, the \placeholder{550} cameras within 50\,m of a bus route have a mean MTA bus share of \placeholder{3.0\%}, against \placeholder{0.5\%} for the other \placeholder{128}. This descriptive correspondence provides an external geographic check on the image-based query ranking.

\paragraph{Street parking.}
Figure~\ref{fig:nyc-street-parking} maps a composite query on pairs of day frames of one view taken 15 minutes apart. It combines a CLIP ``street parking'' score on both frames, the car head of CityPedia without the graph adaptor and the per-cell cosine of the two frames' codes. The car head gives a cell without a car a nonzero probability, so a pair whose view stays the same can pass without a parked car. The 603 dots are thus query rates and not counts of parked cars. The 250 triangles each carry one judged pair, hollow for a curb not occupied or not in view and gray for an unreadable frame, so they check groups of cameras. On cameras new to the rule, human experts saw an occupied curb at \placeholder{43} of 70 top-third and \placeholder{13} of 68 bottom-third street cameras, while on individual pairs its ranking was not shown to differ from zero-shot retrieval with CLIP. A rule fixed before any frame was viewed chose the enlarged 2\,km square in Lower Manhattan, which holds the most of the 49 passing pairs judged occupied (four), and the ten frames below the map are the earlier frames of the ten of these pairs whose cameras have the largest query rate.

\paragraph{Some rare and interesting events.}
A head for people ranks the day of the St Patrick's Day parade highest among Fridays on all \placeholder{3} assessable views of the Fifth Avenue route (Figure~\ref{fig:nyc-parade}).
A second case comes from a list that ranks the half-day and whole-day windows of all camera views by how far the share of patches that the head for people marks rises above the usual level of the same view. Its first window is a Sunday morning in which one human expert noted a marathon (Figure~\ref{fig:nyc-marathon}), and the windows at ranks 2 and 3 are the same morning at two other cameras with the same note. Over the list, the expert judged \placeholder{5} of the 20 windows a crowd or event, against \placeholder{0} of 5 control windows.
A car readout for the curb of one camera fails its check, because only \placeholder{3} of the \placeholder{6} frames with the fewest seed patches, the patches of the curb band on which the readout is active, showed no car where \placeholder{5} were required. The check ranks the day frames of one view by this count, and a human expert judged the six highest and the six lowest, at most one frame per day.

We also noticed a rise of the head for people on a bridge, which one human expert read as an accident with a firefighter and a fire truck. Its window is one afternoon of \placeholder{24} frames and ranks \placeholder{14} of the 20 judged windows on the list of the marathon case. The marathon and the accident are observed cases, and their names are the reading of the expert. Figure~\ref{fig:nyc-bridge-event} shows four frames of this window in time order.

\paragraph{Further query checks.} Three smaller checks set query results on judged frames against other scores or control samples.
On one judged random frame of each of the 421 surface-street cameras in Table~\ref{tab:nyc-studies}, the MTA bus query and a sparse probe, a logistic regression on the largest value of each atom over the $4\times4$-patch cells of the frame, fit for each of three camera folds on the judged frames of the other two, both reach an AUC of \placeholder{0.907}, against \placeholder{0.801} for zero-shot retrieval with CLIP and \placeholder{0.861} for a CLIP probe fit in the same way on the CLIP image embedding. The interval of the difference between the two probes, from \placeholder{$-$0.004} to \placeholder{+0.096}, includes zero.
In Table~\ref{tab:nyc-studies}, the top 20 frames of the sparse code and of the CLIP patch tokens before the SAE show the object about equally often for all five concepts, so these lists cannot separate the two.
An ambulance query returns \placeholder{0} ambulances in 10 frames drawn at random from the 50th to 90th percentile of its scores, while its best cell, the $4\times4$-patch cell that sets the frame score, covers the ambulance on \placeholder{20} of 20 sampled ambulance frames against \placeholder{1} of 20 control boxes, random cells of the same frames that share no patch with the best cell.

\label{layout:supp-text-end}
\clearpage
\begingroup
\setlength{\dblfloatsep}{8pt}
\makeatletter
\setlength{\@dblfptop}{0pt}
\setlength{\@dblfpsep}{8pt}
\setlength{\@dblfpbot}{0pt plus 1fil}
\makeatother
\begin{figure*}[t]
  \centering
  \includegraphics[width=\linewidth]{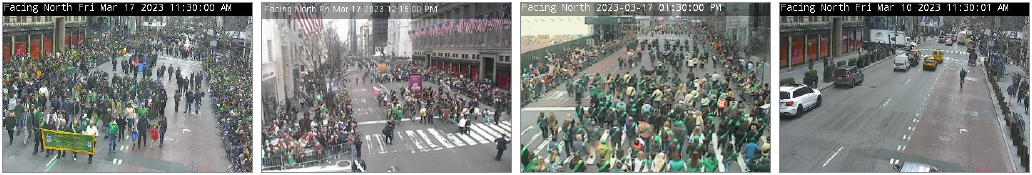}\par\vspace{1pt}
  \makebox[\linewidth][l]{\sffamily\fontsize{7}{8}\selectfont\hspace*{0.00204\linewidth}\makebox[0.24244\linewidth][c]{parade day, 11:30}\hspace{0.00873\linewidth}\makebox[0.24244\linewidth][c]{parade day, 12:15}\hspace{0.00873\linewidth}\makebox[0.24244\linewidth][c]{parade day, 13:30}\hspace{0.00873\linewidth}\makebox[0.24244\linewidth][c]{same view, previous Friday 11:30}}
  \caption{\textbf{The St Patrick's Day parade on Fifth Avenue.} The first three frames come from the three assessable views of the parade route on the parade day, and the last shows the view of the first frame on the previous Friday. For day frames, the people head marks a share of the patches, and its mean between 11:00 and 16:30 ranks the parade day highest among Fridays on all three views.}
  \label{fig:nyc-parade}
\end{figure*}

\begin{figure*}[t]
  \centering
  \includegraphics[width=\linewidth]{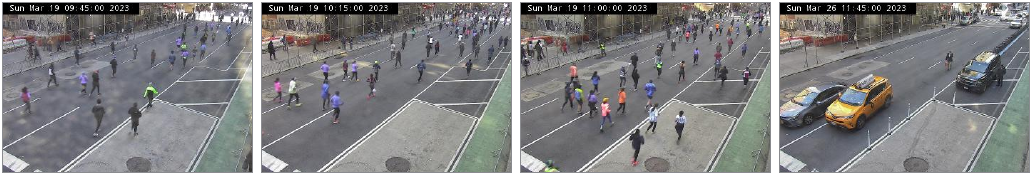}\par\vspace{1pt}
  \makebox[\linewidth][l]{\sffamily\fontsize{7}{8}\selectfont\hspace*{0.00204\linewidth}\makebox[0.24244\linewidth][c]{09:45}\hspace{0.00873\linewidth}\makebox[0.24244\linewidth][c]{10:15}\hspace{0.00873\linewidth}\makebox[0.24244\linewidth][c]{11:00}\hspace{0.00873\linewidth}\makebox[0.24244\linewidth][c]{one week later, 11:45}}
  \caption{\textbf{Marathon event in Manhattan.} The sequence discovered by the rise of the people head marks this Sunday morning event, and a human expert verified a marathon in it. The first three frames come from that morning in time order, and the last shows the same view one week later.}
  \label{fig:nyc-marathon}
\end{figure*}

\begin{figure*}[t]
  \centering
  \includegraphics[width=\linewidth]{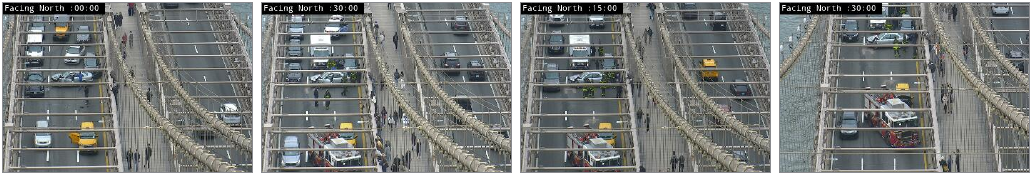}\par\vspace{1pt}
  \makebox[\linewidth][l]{\sffamily\fontsize{7}{8}\selectfont\hspace*{0.00204\linewidth}\makebox[0.24244\linewidth][c]{14:00}\hspace{0.00873\linewidth}\makebox[0.24244\linewidth][c]{14:30}\hspace{0.00873\linewidth}\makebox[0.24244\linewidth][c]{15:15}\hspace{0.00873\linewidth}\makebox[0.24244\linewidth][c]{15:30}}
  \caption{\textbf{A traffic accident on the bridge.} The people head ranks this half-day window high against the camera's own history, and a human expert verified an accident with a firefighter and a fire truck. The four frames come from one afternoon in time order, with the local time under each.}
  \label{fig:nyc-bridge-event}
\end{figure*}

\clearpage
\endgroup
\RemoveFromHook{cmd/@makecol/before}[citypedia-supp-bottom]

\end{document}